\documentclass[letterpaper]{article} 
\usepackage[preprint]{aaai2027}
\usepackage[hyphens]{url}  
\usepackage{graphicx} 
\usepackage{natbib}  
\usepackage{caption} 
\usepackage{booktabs}
\usepackage{multirow}
\usepackage{xcolor}
\usepackage{amsmath}
\usepackage{amssymb}
\usepackage{placeins}

\definecolor{confgray}{gray}{0.25}
\definecolor{venuegray}{gray}{0.45}
\newcommand{\venue}[1]{{\fontsize{7.5}{9}\selectfont\textcolor{venuegray}{#1}}}

\title{TempoSteer: Learning to Compose Time with Lexical Direction Steering for LLM-Based Time Series Forecasting}
\author{
    Zihao Tan\textsuperscript{\rm 1}\equalcontrib,
    Sijin Yu\textsuperscript{\rm 1}\equalcontrib,
    Yaodong Wang\textsuperscript{\rm 2},
    Xin Zhang\textsuperscript{\rm 1}\corresponding
}

\affiliations{
    \textsuperscript{\rm 1}School of Electronic and Information Engineering,
    South China University of Technology, China\\
    \textsuperscript{\rm 2}Artificial Intelligence Research Center,
    CSG Digital Power Grid Group Co., Ltd.\\
    eetzh@mail.scut.edu.cn, eeyusijin@mail.scut.edu.cn, wangyd2@csg.cn, eexinzhang@scut.edu.cn
}

\begin{document}

\maketitle

\begin{abstract}
Large language models have learned broad knowledge and transferable sequence representations through large-scale pretraining. This creates new opportunities for long-term time series forecasting. However, existing methods often use fixed tokenization schemes. These schemes impose rigid temporal groupings and may separate related observations. Directly projecting numerical values into the model space also provides only a weak connection to the lexical structures learned during pretraining. As a result, the semantic priors of the LLM are not fully utilized. We propose TempoSteer, a unified framework for learning both temporal composition and lexical-space guidance. Its Learnable Temporal Interface softly composes observations into compact temporal tokens. It also synthesizes future values from the LLM hidden states. Temporal Lexical Direction Steering extracts compact temporal signatures and maps them to contrastive lexical directions. The resulting instance-specific steering captures directional change, variability, periodicity, and irregularity. Experiments on eight real-world benchmarks show that TempoSteer achieves state-of-the-art overall forecasting performance. Zero-shot evaluations further demonstrate strong cross-dataset transferability.
\end{abstract}

\begin{links}
    \link{Code}{https://github.com/eetslab/TempoSteer}
\end{links}

\section{Introduction}

Long-term time series forecasting predicts an extended future horizon from historical multivariate observations.
It supports decision-making in energy, transportation, finance, and healthcare
\citep{lim2021time,10.1098/rsta.2020.0209,chou2018forecasting,vlahogianni2013testing,sezer2020financial,kaushik2020ai}.
Forecasting research has progressed from recurrent and convolutional models to Transformer-based architectures
\citep{borovykh2017conditional,vaswani2017attention}.
These architectures capture long-range dependencies through decomposition, frequency analysis, patching, and multiscale representation
\citep{zhou2021informer,liu2021pyraformer,wu2021autoformer,zhou2022fedformer,zhang2023crossformer,nie2023a,wu2023timesnet,wang2024timemixer,liu2024itransformer}.
More recently, pretrained language models have been adapted as general sequence backbones.
This paradigm offers a promising way to reuse representations acquired from large-scale language pretraining
\citep{radford2019language,gruver2023large,zhou2023one,jin2024timellm,cao2024tempo,liu2024autotimes}.

\begin{figure}[t]
    \centering
    \includegraphics[width=0.98\columnwidth]{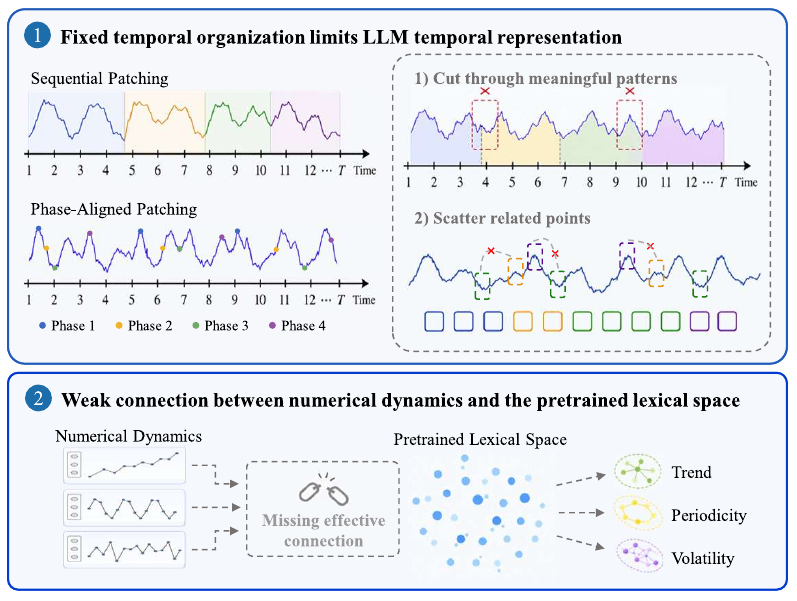}
    \caption{Two interface limitations in LLM-based time series forecasting: fixed temporal organization and weak numerical--lexical connection.}
    \label{fig:motivation}
\end{figure}

Existing LLM-based forecasters typically convert continuous observations into temporal tokens.
They then map these tokens into the hidden space of a pretrained language model via reprogramming, prompting, semantic enhancement, or numerical symbolization
\citep{jin2024timellm,pan2024s,sun2023test,liu2025timecma,qin2025bridging,liu2026semanticenhanced}.
Recent studies have also questioned whether these models effectively exploit the linguistic structure acquired during pretraining
\citep{tan2024language}.
Despite this progress, their effectiveness still depends on the interface between numerical sequences and language models.
As illustrated in Fig.~\ref{fig:motivation}, fixed temporal organization restricts how observations contribute to tokens.
Meanwhile, direct projection into the LLM hidden space does not explicitly connect numerical dynamics with the pretrained lexical space.
These complementary limitations arise at different stages of the interface and should be addressed jointly.

The first limitation arises from how continuous observations are organized before LLM modeling.
Representative methods arrange observations according to local continuity or recurring periodic structure
\citep{nie2023a,wu2023timesnet,lin2024cyclenet}.
Sequential Patching preserves local order, but rigid boundaries may split coherent patterns, while Phase-Aligned Patching may scatter related points under phase drift, irregular periodicity, or strong local variations.
Neither layout is inherently unsuitable; the limitation is that fixed assignments cannot be optimized jointly with the forecasting objective.
We therefore introduce a \textbf{Learnable Temporal Interface (LTI)}, which learns soft temporal composition from a structured base layout and reconstructs the future grid through a paired Forecast Synthesizer.
Together, they form a learnable interface between continuous sequences and temporal tokens.

The second limitation concerns how temporal tokens exploit the lexical geometry acquired during language pretraining.
Existing projection, reprogramming, and prompting mechanisms make numerical representations compatible with the LLM input format
\citep{jin2024timellm,cao2024tempo,pan2024s}.
However, dimensional compatibility does not establish semantic correspondence between numerical dynamics and the pretrained word-embedding space.
The lexical structure learned during pretraining therefore cannot be selectively used according to directional change, stability, periodicity, volatility, or abrupt variation.
To address this issue, we propose \textbf{Temporal Lexical Direction Steering (TLDS)}, which maps a compact temporal signature to signed coefficients over a fixed lexical direction bank.
Their weighted combination produces an instance-specific vector that steers temporal tokens without external text prompts or additional language supervision.

\begin{figure*}[t]
    \centering
    \includegraphics[width=\textwidth]{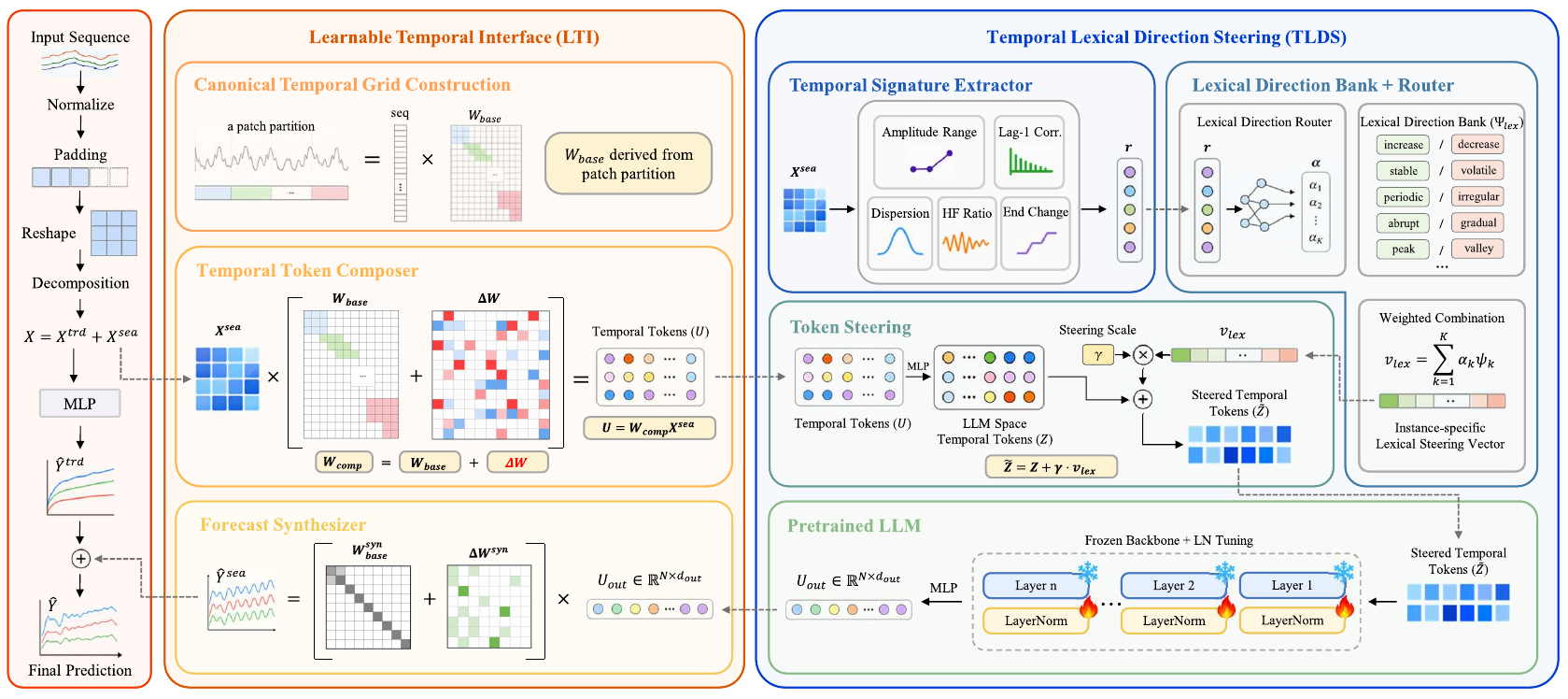}
    \caption{Overview of TempoSteer, which integrates learnable temporal composition and lexical direction steering with a pretrained LLM for long-term time series forecasting.}
    \label{fig:framework}
\end{figure*}

Based on these two principles, we develop \textbf{TempoSteer}, as shown in Fig.~\ref{fig:framework}.
TempoSteer treats the interface between time series and a pretrained LLM as a unified learning problem rather than a fixed preprocessing pipeline.
LTI couples token composition with forecast synthesis, learning a shared temporal composition while retaining a structured initialization.
TLDS complements this by translating numerical dynamics into signed directions in the pretrained lexical space.
These directions steer temporal tokens before LLM modeling.
Together, the two modules determine \emph{where} temporal evidence is aggregated and \emph{how} it is represented in the LLM space.
This design better leverages the pretrained backbone without external text prompts or full-model fine-tuning.

Our contributions are summarized as follows:
\begin{itemize}

    \item We introduce the \textbf{Learnable Temporal Interface}, relaxing rigid observation-to-token assignments through structured, learnable composition and paired forecast synthesis.


    \item We propose \textbf{Temporal Lexical Direction Steering}, converting compact numerical dynamics into an instance-specific combination of pretrained lexical directions.

    \item Experiments on eight long-term forecasting benchmarks, together with zero-shot transfer and controlled analyses, demonstrate the effectiveness of TempoSteer and its two core components.
\end{itemize}

\section{Related Work}

\noindent\textbf{Structured Temporal Representation.}
For a broader overview of deep learning methods and evaluation settings in time-series forecasting, we refer to the background survey by \citep{lim2020time}.
Time-series forecasting methods organize continuous observations through structures such as decomposition, which separates a sequence into components with distinct temporal properties
\citep{theodosiou2011forecasting,wen2019robuststl,dudek2023std}.
Autoformer models trend and seasonal patterns through decomposition, while FEDformer combines decomposition with frequency-domain learning
\citep{wu2021autoformer,zhou2022fedformer}.
Other methods focus on periodic and multiscale structures.
TimesNet transforms temporal variations into two-dimensional representations under multiple periods, CycleNet models recurring cyclic patterns, and MoFo emphasizes periodic-pattern modeling
\citep{wu2023timesnet,lin2024cyclenet,ma2026mofo}.
TimeMixer aggregates information across multiple temporal scales through decomposable mixing
\citep{wang2024timemixer}.
These methods provide useful priors for long-range forecasting, while another line of research investigates how observations should be represented as tokens.
PatchTST divides a sequence into consecutive temporal patches to preserve local context
\citep{nie2023a}.
iTransformer instead represents each variable as a token and models dependencies across variables, while Temporal Query Network studies efficient multivariate temporal querying
\citep{liu2024itransformer,lin2025temporal}.
Recent studies further refine patch construction or incorporate time--frequency information into token representations
\citep{foster1996wavelets,tang2025unlocking,masserano2024enhancing}.
Strong linear baselines have also prompted renewed examination of when complex Transformer structures are necessary
\citep{zeng2023transformers}.
Together, these approaches capture diverse temporal structures, but observation-to-token assignments are usually predefined.
The connection between token organization and future-sequence reconstruction has received comparatively limited attention.

\noindent\textbf{LLM Adaptation and Semantic Enhancement.}
Recent studies adapt pretrained language models to forecasting through numerical representation, prompting, and semantic alignment; GPT4TS directly reuses a pretrained language backbone, while other work studies language models as zero-shot forecasters
\citep{zhou2023one,gruver2023large}.
Time-LLM reprograms temporal representations with pretrained word embeddings, while AutoTimes formulates forecasting as an autoregressive LLM task
\citep{jin2024timellm,liu2024autotimes}.
Prompt-based methods construct language-compatible contexts: PromptCast reformulates forecasting as a prompting task, and TEMPO introduces prompt-based adaptation for temporal modeling
\citep{xue2023promptcast,cao2024tempo}.
Retrieval- and event-augmented approaches further incorporate historical patterns or external context
\citep{wang2024news,yang2025timerag}.
S$^{2}$TS-LLM uses symbolization and segmentation to represent temporal changes and contextual patterns
\citep{qin2025bridging}.
Other methods explore more explicit interaction with pretrained semantic knowledge.
S$^{2}$IP-LLM learns semantic prompts, TEST aligns time-series representations with text prototypes, and TimeCMA performs cross-modal alignment
\citep{pan2024s,sun2023test,liu2025timecma}.
SE-LLM embeds periodic and anomalous characteristics into the semantic space and enhances long- and short-term dependency modeling
\citep{liu2026semanticenhanced}.
These studies enhance semantic interaction through prompts, vocabulary embeddings, text prototypes, symbolized sequences, and cross-modal features, although their use of linguistic knowledge remains under examination
\citep{tan2024language}.
The relation between instance-specific numerical dynamics and the directional geometry of pretrained lexical embeddings remains less explored.

\section{Method}
\label{sec:method}

\subsection{Problem Formulation and Overview}

Given a multivariate historical sequence
$\mathbf{X}\in\mathbb{R}^{B\times L_{\mathrm{in}}\times C}$,
where $B$ is the batch size, $L_{\mathrm{in}}$ is the input length, and $C$ is the number of variables, long-term forecasting aims to predict
$\widehat{\mathbf{Y}}\in\mathbb{R}^{B\times L_{\mathrm{out}}\times C}$
over the next $L_{\mathrm{out}}$ steps.

TempoSteer learns the interface between continuous time series and a pretrained LLM.
We first apply instance-wise normalization along the temporal axis.
Trend and Seasonal Decomposition then separates the normalized input into two components:
\begin{equation}
\begin{aligned}
\mathbf{X}_{\mathrm{norm}}
&=
(\mathbf{X}-\boldsymbol{\mu}_{X})
\oslash\mathbf{s}_{X},
\\
\mathbf{X}_{\mathrm{norm}}
&=
\mathbf{X}^{\mathrm{trd}}
+
\mathbf{X}^{\mathrm{sea}},
\\
\widehat{\mathbf{Y}}^{\mathrm{trd}}
&=
\mathrm{Head}_{\mathrm{trd}}
\bigl(\mathbf{X}^{\mathrm{trd}}\bigr).
\end{aligned}
\label{eq:preprocess}
\end{equation}
Here, $\boldsymbol{\mu}_{X}$ and $\mathbf{s}_{X}$ are the input mean and scale, and $\oslash$ denotes element-wise division.
Following \citet{wu2021autoformer}, we compute
$\mathbf{X}^{\mathrm{trd}}$ by applying a centered moving average
with stride one and endpoint padding to $\mathbf{X}_{\mathrm{norm}}$.
The seasonal component is the residual
$\mathbf{X}^{\mathrm{sea}}=\mathbf{X}_{\mathrm{norm}}-\mathbf{X}^{\mathrm{trd}}$.
The channel-shared Trend Forecasting Head predicts the smooth trend component.
The seasonal component follows the main TempoSteer path.

The Learnable Temporal Interface (LTI) learns how seasonal observations are composed into temporal tokens and how output tokens are synthesized into future values.
Temporal Lexical Direction Steering (TLDS) connects the observed numerical dynamics with the pretrained lexical geometry.
The resulting tokens are processed by the pretrained LLM.
Finally, the seasonal and trend predictions are fused and restored to the original scale.

\subsection{Learnable Temporal Interface}

LTI parameterizes both directions between continuous temporal grids and compact temporal tokens.
Its Temporal Token Composer operates before the LLM, while its paired Forecast Synthesizer operates after the LLM.
Both components start from a patch-dependent structural prior and relax its fixed assignment through trainable updates.

\noindent\textbf{Canonical Temporal Grid Construction.}
The seasonal component is first padded according to the selected patching scheme.
Channel folding treats each sample--variable sequence independently, and the resulting sequences are denoted by
$\mathbf{X}^{\mathrm{sea}}_{c}$.
These operations only prepare a canonical sequence for subsequent temporal composition.

The canonical sequence supports two alternative patching schemes.
Sequential Patching groups consecutive observations in the padded
seasonal sequence and preserves their temporal order within each patch
\citep{nie2023a}.
Phase-Aligned Patching groups observations at the same phase across different cycles, following the cross-period organization used in SparseTSF
\citep{lin2024sparsetsf}.
Let $i$ be the zero-based segment index, $p$ the zero-based offset
within a period of length $P$, and $d_{\mathrm{in}}$ the token
feature width for the selected patching scheme. Column $iP+p$ of
$\mathbf{W}_{\mathrm{base}}$ corresponds to the input observation
at that position. Its unit entry lies at row $i d_{\mathrm{in}}+p$
for Sequential Patching and at row $p d_{\mathrm{in}}+i$ for
Phase-Aligned Patching. All other entries in the column are zero.

\noindent\textbf{Temporal Token Composer.}
Although the patch-dependent base provides a useful temporal structure, it still imposes a fixed observation-to-token assignment.
We relax this assignment with a trainable update:
\begin{equation}
\begin{aligned}
\mathbf{W}_{\mathrm{comp}}
&=
\mathbf{W}_{\mathrm{base}}
+
\Delta\mathbf{W},
\\
\mathbf{U}
&=
\mathrm{reshape}
\left(
\mathbf{W}_{\mathrm{comp}}
\mathbf{X}^{\mathrm{sea}}_{c}
\right).
\end{aligned}
\label{eq:composer}
\end{equation}
Here, $\mathbf{W}_{\mathrm{base}}$ is fixed, whereas
$\Delta\mathbf{W}$ is optimized with the forecasting objective.
Their sum forms the Composition Weight
$\mathbf{W}_{\mathrm{comp}}$.

The matrix product first produces a flattened collection of token features.
The $\mathrm{reshape}(\cdot)$ operation reorganizes these values into $N$ Numerical Temporal Tokens, each with feature dimension $d_{\mathrm{in}}$.
It changes only the tensor organization and introduces no additional parameters.

The additive parameterization preserves the patch-dependent prior while allowing temporal support to cross its rigid boundaries.
Observations that provide related forecasting evidence can contribute to the same token even when they belong to different initial patches.
Less useful positions can receive smaller contributions.
The learned $\mathbf{W}_{\mathrm{comp}}$ is shared across inputs and is not generated separately for each instance. Therefore, LTI provides task-level rather than instance-specific adaptation; instance-specific modulation is introduced separately by TLDS.

A trainable linear projection maps $\mathbf{U}$ into the LLM hidden space and produces the LLM-Space Temporal Tokens $\mathbf{Z}$.
This projection only changes the feature dimension.
The explicit interaction with the pretrained lexical geometry is introduced by TLDS.

\noindent\textbf{Forecast Synthesizer.}
The output side follows the same base-plus-update principle.
Row $jP+p$ of $\mathbf{W}^{\mathrm{syn}}_{\mathrm{base}}$
corresponds to offset $p$ in segment $j$ of the padded future grid.
Let $d_{\mathrm{out}}$ be the output token feature width for the
selected patching scheme. For Phase-Aligned Patching, this row has
a unit entry at column $p d_{\mathrm{out}}+j$. For Sequential
Patching, the entries at columns $i d_{\mathrm{out}}+p$ are the
linear interpolation weights for the source segments $i$ at the
same offset $p$. All remaining entries are zero.
An independent trainable update relaxes this initial output assignment:
\begin{equation}
\mathbf{W}_{\mathrm{syn}}
=
\mathbf{W}^{\mathrm{syn}}_{\mathrm{base}}
+
\Delta\mathbf{W}^{\mathrm{syn}}.
\label{eq:synthesis_weight}
\end{equation}
The input and output updates are not tied.
The temporal support required to encode historical evidence may differ from that required to generate future values.
The Temporal Token Composer and Forecast Synthesizer therefore form a complete interface between continuous sequences and temporal tokens.

\subsection{Temporal Lexical Direction Steering}

Mapping numerical tokens into the LLM hidden dimension only ensures dimensional compatibility.
It does not specify which structures in the pretrained lexical space are relevant to the current sequence.
TLDS establishes this connection through a Temporal Signature Extractor, a Lexical Direction Bank and Router, and Token Steering.

\noindent\textbf{Temporal Signature Extractor.}
For each canonical seasonal sequence
$\mathbf{x}=(x_1,\ldots,x_{\bar{L}})^{\mathsf{T}}$,
where $\bar{L}$ is its padded length, we construct the compact Temporal Signature
\begin{equation}
\mathbf{r}
=
\left[
\delta,\,
\sigma_r,\,
\rho_1,\,
\eta_{\mathrm{hf}},\,
a_{\mathrm{rng}}
\right].
\label{eq:signature}
\end{equation}
Let $\bar{x}$ denote the temporal mean.
We further define the spectral energy over a frequency set
$\mathcal{A}$ as
$\mathcal{E}(\mathcal{A})
=
\sum_{\omega\in\mathcal{A}}
|\mathcal{F}(\mathbf{x})_{\omega}|^2$,
where $\mathcal{F}$ denotes the real Fourier transform.
The five statistics are
\begin{equation}
\begin{aligned}
\delta
&=
x_{\bar{L}}-x_1,
\\
\sigma_r
&=
\sqrt{
\frac{1}{\bar{L}}
\sum_{t=1}^{\bar{L}}
(x_t-\bar{x})^2
},
\\
\rho_1
&=
\mathrm{corr}
\bigl(
x_{1:\bar{L}-1},
x_{2:\bar{L}}
\bigr),
\\
\eta_{\mathrm{hf}}
&=
\frac{
\mathcal{E}(\Omega_{\mathrm{hf}})
}{
\mathcal{E}(\Omega)+\epsilon
},
\\
a_{\mathrm{rng}}
&=
\max_t x_t-\min_t x_t.
\end{aligned}
\label{eq:signature_statistics}
\end{equation}
Here, $\Omega$ is the complete frequency set,
$\Omega_{\mathrm{hf}}$ contains its high-frequency half, and $\epsilon$ ensures numerical stability.
The statistics describe end change, dispersion, local persistence, high-frequency energy, and amplitude range.
They are computed deterministically and introduce no trainable parameters.

\noindent\textbf{Lexical Direction Bank and Router.}
We construct $K$ lexical directions from contrastive word pairs.
The selected pairs cover change direction, stability, smoothness, periodic regularity, amplitude, and abruptness.
Let $\mathbf{e}(w)$ denote the pretrained embedding of word $w$, and let
$\mathbf{d}_k=\mathbf{e}(w_k^{+})-\mathbf{e}(w_k^{-})$.
The normalized directions form the Lexical Direction Bank:
\begin{equation}
\begin{aligned}
\boldsymbol{\psi}_k
&=
\frac{\mathbf{d}_k}
{\lVert\mathbf{d}_k\rVert_2},
\\
\boldsymbol{\Psi}_{\mathrm{lex}}
&=
[
\boldsymbol{\psi}_1;
\ldots;
\boldsymbol{\psi}_K
].
\end{aligned}
\label{eq:direction_bank}
\end{equation}
When a word is divided into multiple subtokens, their embeddings are averaged before computing the direction.
The direction bank is fixed during training.
It therefore preserves directional structures already encoded in the pretrained lexical space instead of learning arbitrary semantic vectors.

A trainable two-layer Lexical Direction Router
$g_{\phi}$ maps the Temporal Signature to one coefficient for each lexical direction.
The coefficients are signed.
They control both the orientation and strength of movement along each contrastive lexical axis.

\noindent\textbf{Token Steering.}
Let $\mathbf{Z}$ denote the numerical temporal tokens $\mathbf{U}$
after linear projection into the LLM hidden space. The signed routing
coefficients combine the lexical directions into an instance-specific
steering vector that is added to each token.
\begin{equation}
\begin{aligned}
\boldsymbol{\alpha}
&=
\tanh
\bigl(
g_{\phi}(\mathbf{r})
\bigr),
\\
\mathbf{v}_{\mathrm{lex}}
&=
\sum_{k=1}^{K}
\alpha_k\boldsymbol{\psi}_k,
\\
\widetilde{\mathbf{Z}}
&=
\mathbf{Z}
+
\gamma\mathbf{v}_{\mathrm{lex}}.
\end{aligned}
\label{eq:steering}
\end{equation}
Here, $\boldsymbol{\alpha}$ contains the signed routing coefficients, and $\gamma$ is a trainable global steering scale.
One $\mathbf{v}_{\mathrm{lex}}$ is computed for each sample--variable instance and broadcast to all temporal tokens of that instance.

This shared steering preserves the relative temporal organization produced by LTI.
At the same time, it shifts the token set toward lexical directions selected from the current numerical dynamics.
TLDS does not generate natural-language prompts, retrieve vocabulary tokens, or assign a separate lexical vector to each temporal token.

\subsection{Pretrained LLM and Forecast Generation}
\label{sec:llm_forecast}

The Steered Temporal Tokens $\widetilde{\mathbf{Z}}$ are passed directly to a truncated pretrained LLM.
All pretrained parameters are frozen except the LayerNorm parameters, which are optimized together with the task-specific components.
No textual prompt, time-marker embedding, or cross-attention branch is used.

The LLM produces
$\mathbf{H}_{\mathrm{llm}}
=
\mathrm{LLM}(\widetilde{\mathbf{Z}})$.
A trainable linear output projection then maps the hidden states to the Output Temporal Tokens
$\mathbf{U}_{\mathrm{out}}$.

The future sequence is padded according to the selected patching scheme, producing a layout-compatible output grid of length $\bar{L}_{\mathrm{out}}$.
Using the synthesis mapping defined in Eq.~\eqref{eq:synthesis_weight}, the Forecast Synthesizer computes
$\widehat{\mathbf{X}}^{\mathrm{sea}}_{c}
=
\mathbf{W}_{\mathrm{syn}}
\mathrm{vec}(\mathbf{U}_{\mathrm{out}})$.
Here, $\mathrm{vec}(\cdot)$ flattens the token and feature axes for each sample--variable instance.
The canonical output is then reshaped and cropped to the required length $L_{\mathrm{out}}$, yielding the seasonal prediction
$\widehat{\mathbf{Y}}^{\mathrm{sea}}$.

Finally, the seasonal and trend predictions are fused in the normalized space and restored using the saved input statistics:
\begin{equation}
\widehat{\mathbf{Y}}
=
\left(
\widehat{\mathbf{Y}}^{\mathrm{sea}}
+
\widehat{\mathbf{Y}}^{\mathrm{trd}}
\right)
\odot\mathbf{s}_{X}
+
\boldsymbol{\mu}_{X}.
\label{eq:final_forecast}
\end{equation}
All task-specific parameters and the LayerNorm parameters are optimized jointly under the forecasting objective.

\section{Experiments}
\label{sec:experiments}

We evaluate TempoSteer on long-term time series forecasting and cross-dataset zero-shot transfer.
We further conduct controlled ablations and diagnostic analyses to examine the roles of LTI and TLDS.
The experiments evaluate forecasting effectiveness, transferability, component necessity, and the behavior of the two proposed mechanisms.

\subsection{Experimental Setup}
\label{sec:experimental_setup}

\noindent\textbf{Datasets and Protocol.}
We conduct experiments on eight widely used forecasting benchmarks.
They include ETTh1, ETTh2, ETTm1, ETTm2, and Electricity (ECL)
\citep{wu2023timesnet}, together with Weather
\citep{wu2021autoformer}, Solar
\citep{liu2023koopa}, and Traffic
\citep{lai2017modeling}.
These datasets cover different application domains, sampling frequencies, and variable scales.
Following One Fits All
\citep{zhou2023one}, we adopt the standard experimental settings with the random seed fixed to 22 and set the look-back window to
$L_{\mathrm{in}}=512$.
The prediction horizons are
$\{96,192,336,720\}$.
We use mean squared error (MSE) and mean absolute error (MAE) as evaluation metrics.
Lower values indicate better performance. Full details are provided in the Appendix.

\noindent\textbf{Baselines.}
We compare TempoSteer with representative methods from different forecasting paradigms.
For LLM-based approaches, we include S$^{2}$TS-LLM
\citep{qin2025bridging},
S$^{2}$IP-LLM
\citep{pan2024s},
SE-LLM
\citep{liu2026semanticenhanced},
and Time-LLM
\citep{jin2024timellm}.
For Transformer-based forecasting, we include iTransformer
\citep{liu2024itransformer}
and PatchTST
\citep{nie2023a}.
We further include TimeMixer
\citep{wang2024timemixer}
as a representative MLP-based model and TimesNet
\citep{wu2023timesnet}
as a representative convolution-based model.
These baselines cover recent LLM adaptation strategies and strong numerical forecasting architectures.

\noindent\textbf{Implementation Details.}
We employ a truncated GPT-2 backbone with four Transformer blocks.
All pretrained parameters are frozen except the LayerNorm parameters.
The LayerNorm parameters and task-specific components are optimized jointly.
All experiments are conducted on an NVIDIA RTX 3090 GPU.
We follow the official implementations and recommended settings of the baselines whenever available.
Each experiment is repeated three times, and the average result is reported.

\begin{table*}[t]
\centering
\small
\setlength{\tabcolsep}{1mm}

\begin{tabular}{
@{}c|
cc|cc|cc|cc|cc|cc|cc|cc|cc
@{}
}
\toprule

\multirow[c]{2}{*}{Method}
& \multicolumn{2}{c|}{\textbf{TempoSteer}}
& \multicolumn{2}{c|}{$S^{2}$TS-LLM}
& \multicolumn{2}{c|}{$S^{2}$IP-LLM}
& \multicolumn{2}{c|}{SE-LLM}
& \multicolumn{2}{c|}{Time-LLM}
& \multicolumn{2}{c|}{TimeMixer}
& \multicolumn{2}{c|}{iTrans.}
& \multicolumn{2}{c|}{PatchTST}
& \multicolumn{2}{c}{TimesNet}
\\

& \multicolumn{2}{c|}{\textcolor{confgray}{Ours}}
& \multicolumn{2}{c|}{\textcolor{confgray}{NeurIPS'25}}
& \multicolumn{2}{c|}{\textcolor{confgray}{ICML'24}}
& \multicolumn{2}{c|}{\textcolor{confgray}{ICLR'26}}
& \multicolumn{2}{c|}{\textcolor{confgray}{ICLR'24}}
& \multicolumn{2}{c|}{\textcolor{confgray}{ICLR'24}}
& \multicolumn{2}{c|}{\textcolor{confgray}{ICLR'24}}
& \multicolumn{2}{c|}{\textcolor{confgray}{ICLR'23}}
& \multicolumn{2}{c}{\textcolor{confgray}{ICLR'23}}
\\

\midrule

Metric
& MSE & MAE
& MSE & MAE
& MSE & MAE
& MSE & MAE
& MSE & MAE
& MSE & MAE
& MSE & MAE
& MSE & MAE
& MSE & MAE
\\

\midrule

ETTh1
& \textbf{0.401} & \textbf{0.424}
& \underline{0.410} & \underline{0.432}
& 0.419 & 0.436
& 0.430 & 0.441
& 0.426 & 0.435
& 0.447 & 0.440
& 0.454 & 0.447
& 0.469 & 0.454
& 0.458 & 0.450
\\

ETTh2
& \textbf{0.309} & \textbf{0.368}
& \underline{0.334} & \underline{0.382}
& 0.356 & 0.402
& 0.409 & 0.428
& 0.361 & 0.398
& 0.364 & 0.395
& 0.383 & 0.407
& 0.387 & 0.407
& 0.414 & 0.427
\\

ETTm1
& \underline{0.349} & \underline{0.383}
& \textbf{0.344} & \textbf{0.378}
& 0.352 & 0.387
& 0.370 & 0.397
& 0.354 & 0.384
& 0.381 & 0.395
& 0.407 & 0.410
& 0.387 & 0.400
& 0.400 & 0.406
\\

ETTm2
& \textbf{0.256} & \textbf{0.317}
& \underline{0.259} & \underline{0.319}
& 0.262 & 0.323
& 0.287 & 0.338
& 0.275 & 0.334
& 0.275 & 0.323
& 0.288 & 0.332
& 0.281 & 0.326
& 0.291 & 0.333
\\

Weather
& \textbf{0.223} & \textbf{0.262}
& \underline{0.224} & \underline{0.264}
& 0.229 & 0.267
& 0.232 & 0.268
& 0.237 & 0.269
& 0.240 & 0.271
& 0.258 & 0.278
& 0.259 & 0.281
& 0.259 & 0.287
\\

ECL
& \textbf{0.160} & \textbf{0.254}
& 0.168 & 0.267
& 0.168 & 0.265
& 0.168 & \underline{0.263}
& \underline{0.167} & 0.264
& 0.182 & 0.272
& 0.178 & 0.270
& 0.216 & 0.304
& 0.192 & 0.295
\\

Solar
& \textbf{0.196} & \underline{0.259}
& 0.207 & 0.264
& \textbf{0.196} & 0.264
& 0.222 & \textbf{0.254}
& 0.263 & 0.335
& 0.227 & 0.281
& 0.213 & 0.291
& \underline{0.202} & 0.269
& 0.213 & 0.295
\\

Traffic
& \textbf{0.395} & \underline{0.274}
& 0.424 & 0.296
& 0.408 & 0.288
& \underline{0.397} & \textbf{0.265}
& 0.407 & 0.289
& 0.484 & 0.297
& 0.428 & 0.282
& 0.481 & 0.304
& 0.620 & 0.336
\\

\bottomrule
\end{tabular}

\caption{Long-term forecasting results averaged over horizons $\{96,192,336,720\}$. Lower is better; best and second-best results are bold and underlined. Full results are provided in the Appendix.}
\label{tab:long_term_forecasting}
\end{table*}

\subsection{Long-Term Forecasting}
\label{sec:main_results}

Table~\ref{tab:long_term_forecasting} evaluates TempoSteer across datasets with diverse temporal characteristics.
TempoSteer achieves the best or tied-best MSE on seven of the eight datasets and the best MAE on five datasets.
It remains the second-best method in the other comparisons.
This consistent ranking demonstrates strong performance across hourly, minute-level, and high-dimensional multivariate settings.

The strongest competing results mainly come from recent LLM-based methods.
TempoSteer nevertheless performs favorably against S$^{2}$TS-LLM, S$^{2}$IP-LLM, SE-LLM, and Time-LLM on most datasets.
It also maintains clear competitiveness against numerical architectures such as TimeMixer, iTransformer, PatchTST, and TimesNet.
S$^{2}$TS-LLM performs slightly better on ETTm1, while SE-LLM obtains the lowest MAE on Solar and Traffic.
TempoSteer remains among the top two methods in these cases.

We attribute this broad competitiveness to the complementary roles of the two proposed components.
LTI learns how temporal observations should be composed into tokens and synthesized into future values.
TLDS further connects instance-specific numerical dynamics with the pretrained lexical geometry.
Together, they provide a more effective interface for using the pretrained LLM in forecasting.

\begin{table*}[t]
\centering
\small
\setlength{\tabcolsep}{1mm}

\begin{tabular}{
@{}c|
cc|cc|cc|cc|cc|cc|cc|cc
@{}
}
\toprule

\multirow[c]{2}{*}{Methods}
& \multicolumn{2}{c|}{\textbf{TempoSteer}}
& \multicolumn{2}{c|}{$\mathrm{S}^{2}$TS-LLM}
& \multicolumn{2}{c|}{$\mathrm{S}^{2}$IP-LLM}
& \multicolumn{2}{c|}{Time-LLM}
& \multicolumn{2}{c|}{TimeMixer}
& \multicolumn{2}{c|}{iTrans.}
& \multicolumn{2}{c|}{PatchTST}
& \multicolumn{2}{c}{TimesNet}
\\

& \multicolumn{2}{c|}{\textcolor{confgray}{Ours}}
& \multicolumn{2}{c|}{\textcolor{confgray}{NeurIPS'25}}
& \multicolumn{2}{c|}{\textcolor{confgray}{ICML'24}}
& \multicolumn{2}{c|}{\textcolor{confgray}{ICLR'24}}
& \multicolumn{2}{c|}{\textcolor{confgray}{ICLR'24}}
& \multicolumn{2}{c|}{\textcolor{confgray}{ICLR'24}}
& \multicolumn{2}{c|}{\textcolor{confgray}{ICLR'23}}
& \multicolumn{2}{c}{\textcolor{confgray}{ICLR'23}}
\\

\midrule

Metric
& MSE & MAE
& MSE & MAE
& MSE & MAE
& MSE & MAE
& MSE & MAE
& MSE & MAE
& MSE & MAE
& MSE & MAE
\\

\midrule

$\mathrm{ETTh1}\rightarrow\mathrm{ETTh2}$
& \textbf{0.317} & \textbf{0.370}
& \underline{0.341} & \underline{0.387}
& 0.403 & 0.417
& 0.384 & 0.409
& 0.374 & 0.397
& 0.457 & 0.455
& 0.380 & 0.405
& 0.421 & 0.431
\\

$\mathrm{ETTh2}\rightarrow\mathrm{ETTh1}$
& \textbf{0.464} & \textbf{0.470}
& \underline{0.550} & \underline{0.513}
& 0.669 & 0.560
& 0.663 & 0.540
& 0.726 & 0.579
& 0.868 & 0.625
& 0.565 & \underline{0.513}
& 0.865 & 0.621
\\

$\mathrm{ETTm1}\rightarrow\mathrm{ETTm2}$
& \underline{0.270} & \underline{0.326}
& \textbf{0.268} & \textbf{0.323}
& 0.304 & 0.347
& 0.311 & 0.343
& 0.303 & 0.340
& 0.319 & 0.363
& 0.296 & 0.334
& 0.322 & 0.354
\\

$\mathrm{ETTm2}\rightarrow\mathrm{ETTm1}$
& \textbf{0.485} & \textbf{0.462}
& \underline{0.496} & \textbf{0.462}
& 0.622 & 0.532
& 0.588 & 0.503
& 0.556 & \underline{0.481}
& 0.706 & 0.572
& 0.568 & 0.492
& 0.769 & 0.567
\\

\bottomrule
\end{tabular}

\caption{Cross-dataset zero-shot forecasting results within the ETT benchmark family. Lower is better; best and second-best results are bold and underlined.}
\label{tab:cross_domain_forecasting}
\end{table*}

\subsection{Zero-Shot Transfer}
\label{sec:zero_shot}

We evaluate zero-shot forecasting under a cross-dataset transfer protocol within the ETT benchmark family.
The model is trained on a source dataset and directly evaluated on an unseen target dataset.
No target-domain training or adaptation is used.
We consider bidirectional transfer between ETTh1 and ETTh2 and between ETTm1 and ETTm2.

As reported in Table~\ref{tab:cross_domain_forecasting}, TempoSteer achieves the best MSE in three of the four transfer directions.
It also obtains the best or tied-best MAE in three directions.
The advantage is especially clear for the bidirectional transfer between ETTh1 and ETTh2.
S$^{2}$TS-LLM is slightly better for
$\mathrm{ETTm1}\rightarrow\mathrm{ETTm2}$, while the two methods achieve the same MAE for
$\mathrm{ETTm2}\rightarrow\mathrm{ETTm1}$.

These results show that the learned interface is not restricted to the source training distribution.
The temporal organization learned by LTI and the instance-specific steering provided by TLDS remain useful across related ETT datasets.
The conclusion is limited to the evaluated transfer settings and does not imply universal cross-dataset generalization.

\subsection{Ablation Studies}
\label{sec:ablation}

\begin{figure}[t]
    \centering
    \includegraphics[width=\columnwidth]{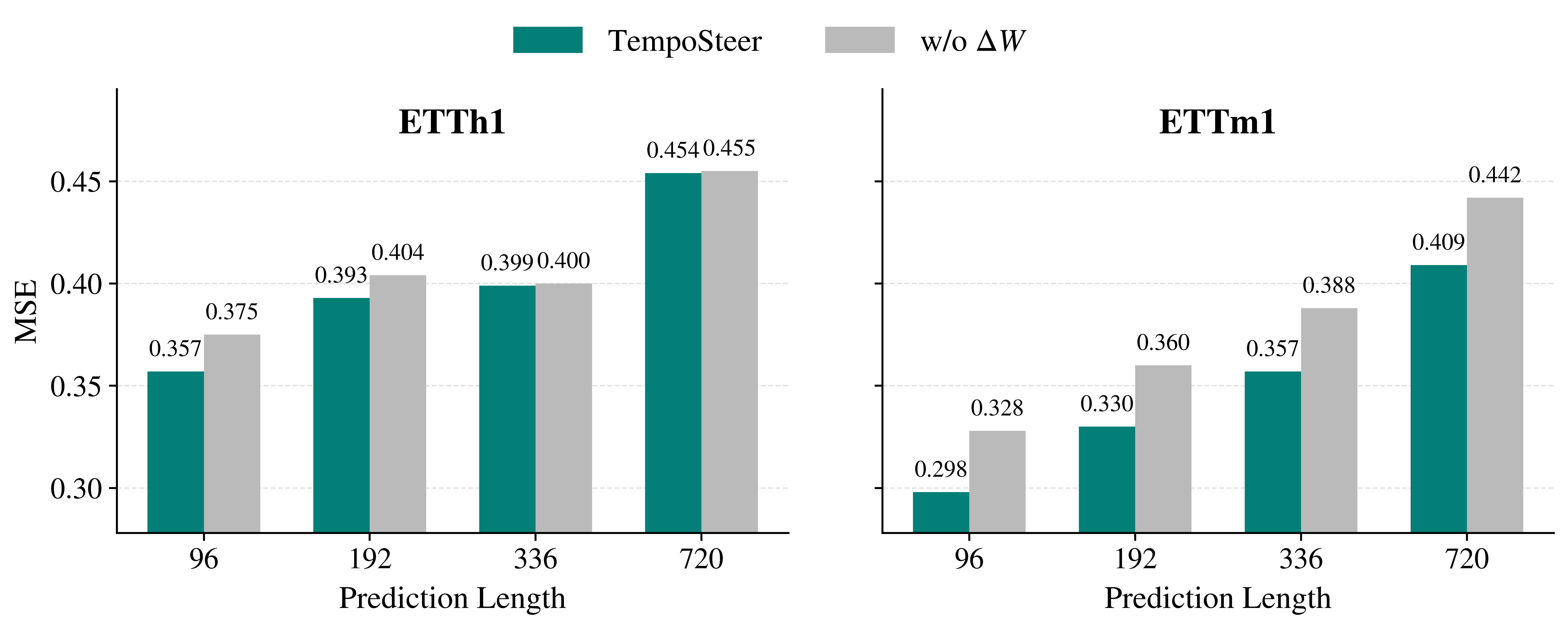}
    \caption{MSE comparison with and without the learnable temporal update $\Delta\mathbf{W}$.}
    \label{fig:delta_ablation}
\end{figure}

\noindent\textbf{Learnable Temporal Update.}
We first remove the learnable update $\Delta\mathbf{W}$ and retain only the structured temporal base.
Figure~\ref{fig:delta_ablation} compares the two variants on ETTh1 and ETTm1 across four forecasting horizons.

Removing $\Delta\mathbf{W}$ increases MSE in all eight settings.
The degradation is more visible on ETTm1, while the difference is smaller for ETTh1 at the longest horizon.
The consistent direction of the change confirms that the structured base alone is insufficient.
The learnable update allows the Temporal Token Composer to reorganize temporal support according to the forecasting objective.

\noindent\textbf{Lexical Direction Design.}
We next compare the proposed Lexical Direction Bank with several alternatives.
The results are reported in Table~\ref{tab:lexical_direction_ablation}.

\begin{table}[t]
\centering

\begin{tabular*}{0.80\columnwidth}{
@{\extracolsep{\fill}}lcc@{}
}
\toprule
Method & MSE & MAE \\
\midrule

\textbf{TempoSteer}
& \textbf{0.330}
& \textbf{0.370}
\\

w/o Lexical Directions
& 0.347
& 0.384
\\

w/ Nearest Words
& 0.342
& 0.381
\\

w/ Random Words
& 0.348
& 0.385
\\

\bottomrule
\end{tabular*}

\caption{Lexical-direction ablation on ETTm1 with prediction length 192. Lower is better.}
\label{tab:lexical_direction_ablation}
\end{table}

Removing Lexical Directions degrades both MSE and MAE.
Random Words provide no meaningful improvement over removing the mechanism.
Nearest Words perform better than the other alternatives, but still underperform the full model.
These comparisons indicate that the gain does not arise from adding arbitrary vocabulary information.
The contrastive differences used by the Lexical Direction Bank provide a more suitable directional structure for steering temporal tokens.

\subsection{Mechanism Analysis}
\label{sec:mechanism_analysis}

The following analyses are conducted on ETTm1 with a prediction length of 336.
They aggregate evaluation samples rather than selecting a single favorable example.

\subsubsection{Normalized Phase Interaction}
\label{sec:phase_interaction}

We examine how the learned update changes the interaction between token and input phases.
The absolute update magnitude is aggregated over the token-feature and historical-cycle dimensions and normalized for each token.

\begin{figure}[t]
    \centering
    \includegraphics[width=0.6\columnwidth]{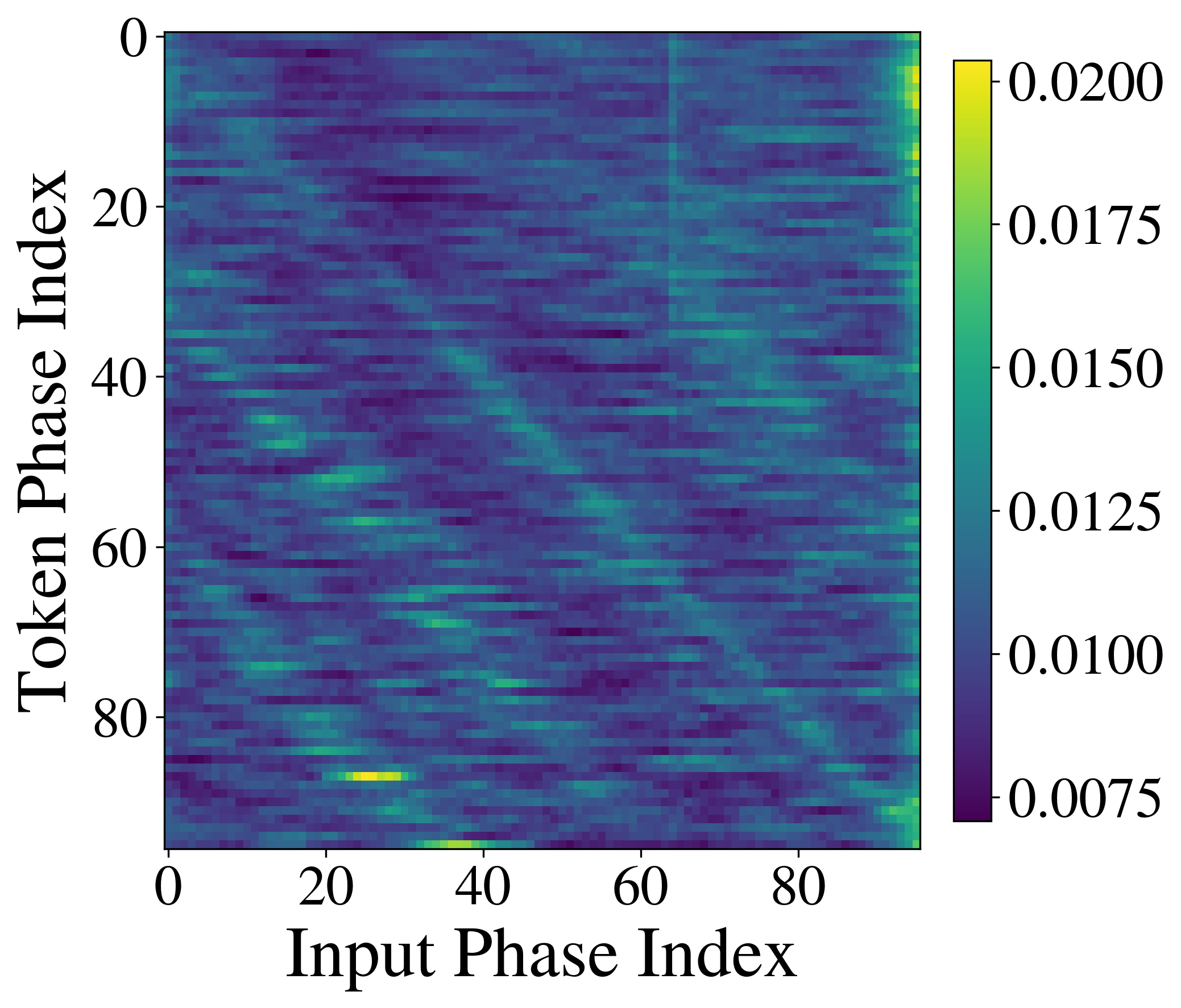}
    \caption{Normalized interaction strength between token phases and input phases.}
    \label{fig:phase_interaction}
\end{figure}

Figure~\ref{fig:phase_interaction} shows a non-uniform pattern with concentrated and off-diagonal interactions.
The update therefore allows each token to collect evidence from a broader, phase-dependent temporal support rather than merely rescaling its initial assignment.
This behavior illustrates how LTI relaxes the predefined temporal layout while retaining its structured initialization.

\subsubsection{Circular Phase Adaptation}
\label{sec:phase_shift}

We compare the circular phase centers induced by the initial and learned composition weights.
For each token, their shortest circular distance is used as the phase shift.

\begin{figure}[t]
    \centering
    \includegraphics[width=0.8\columnwidth]{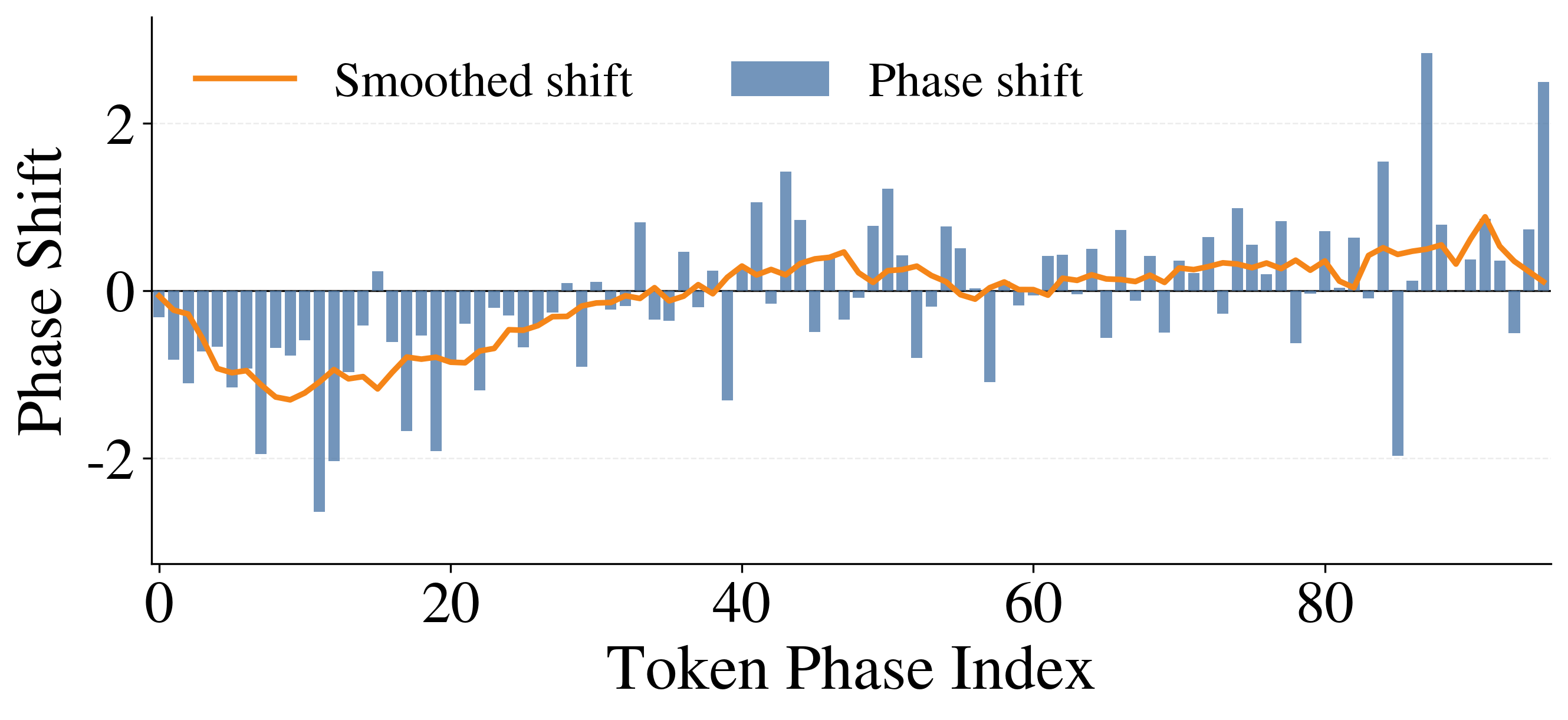}
    \caption{Circular phase shifts before and after learning the temporal composition weights.}
    \label{fig:phase_shift}
\end{figure}

Figure~\ref{fig:phase_shift} shows non-zero displacements that vary across token positions and form a locally smooth trend.
The changes are therefore not limited to isolated random perturbations.
This result shows that LTI systematically adjusts temporal support while treating the phase prior as an initialization rather than a fixed organization.

\subsubsection{Lexical Direction Distribution}
\label{sec:direction_distribution}

We inspect the signed coefficients produced by the Lexical Direction Router.
The violin plots summarize their distributions across evaluation samples.

\begin{figure}[t]
    \centering
    \includegraphics[width=0.6\columnwidth]{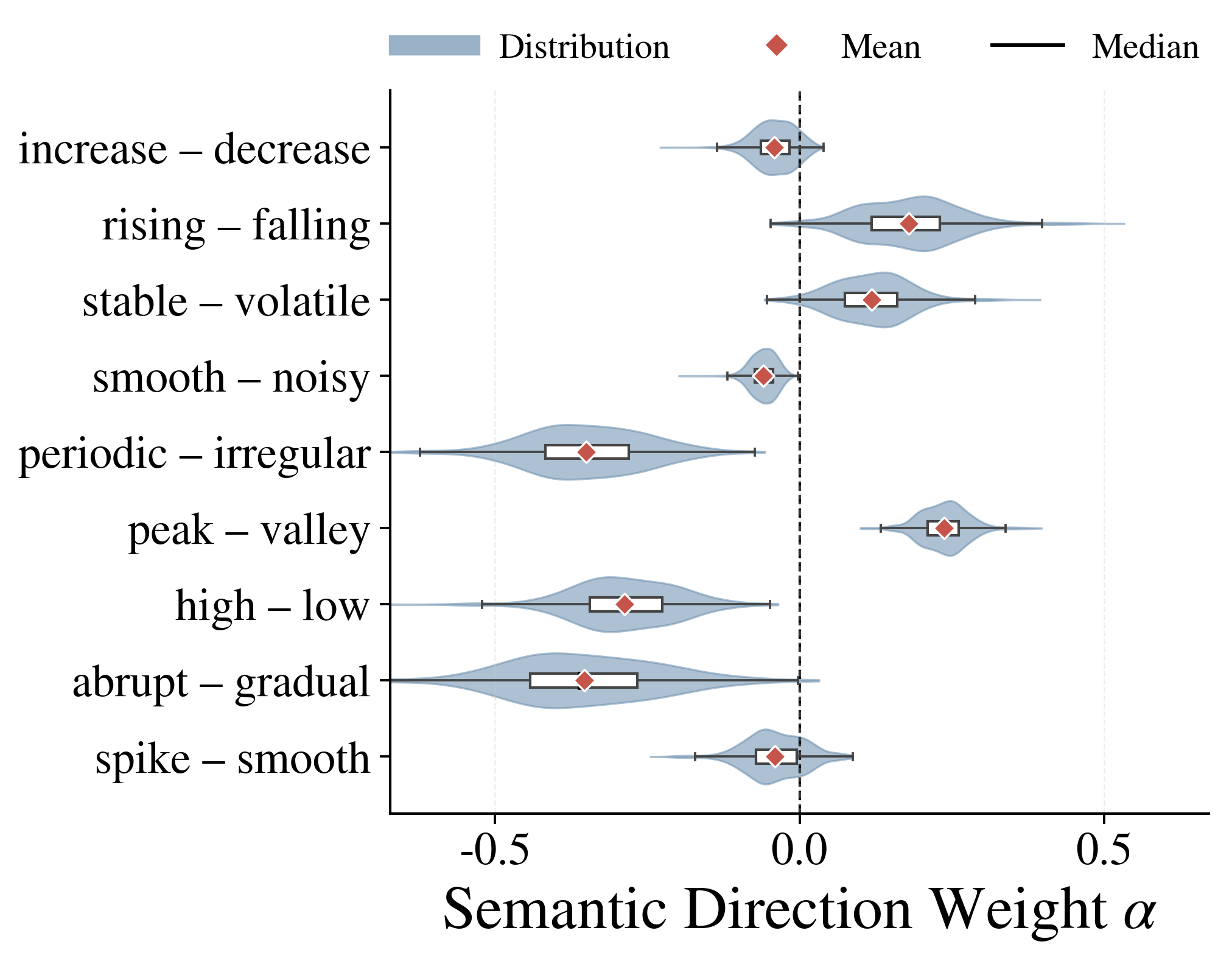}
    \caption{Distributions of the signed coefficients for different lexical directions.}
    \label{fig:direction_distribution}
\end{figure}

Figure~\ref{fig:direction_distribution} reveals distinct signs, means, and dispersion levels across lexical directions.
The Router therefore neither collapses to a constant coefficient pattern nor treats all lexical axes equally.
This diversity enables TLDS to construct an instance-specific Lexical Steering Vector.

\subsubsection{Statistic-Conditioned Direction Response}
\label{sec:direction_response}

We finally examine whether routing coefficients vary with the numerical dynamics captured by the Temporal Signature.
Each statistic is divided into ten quantile groups, and the mean coefficient is reported with its 95\% confidence interval.

\begin{figure}[t]
    \centering
    \includegraphics[width=0.6\columnwidth]{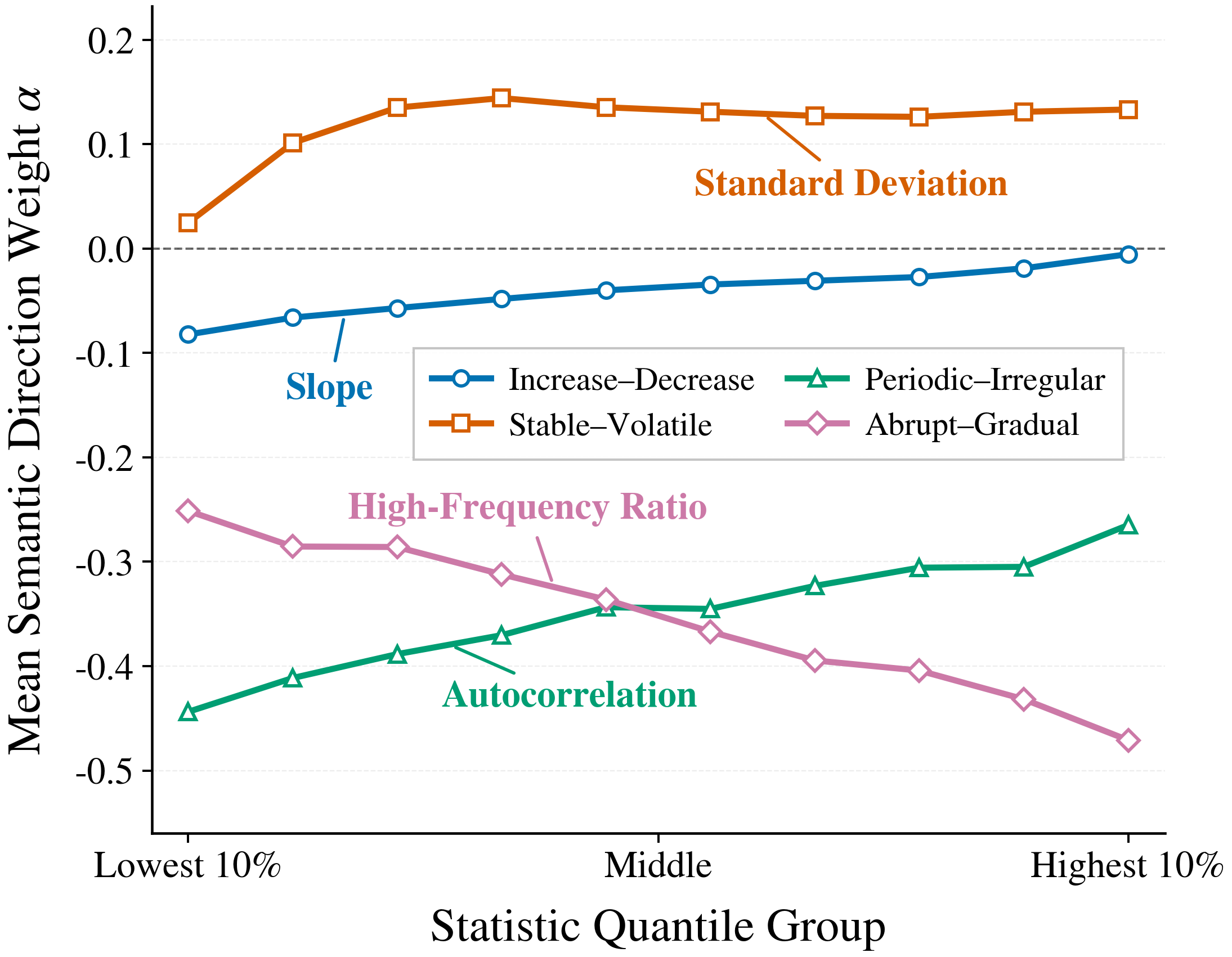}
    \caption{Lexical direction responses across temporal-statistic quantiles.}
    \label{fig:direction_response}
\end{figure}

Figure~\ref{fig:direction_response} shows distinct response patterns for directional change, dispersion, autocorrelation, and high-frequency variation.
The Router therefore changes the signed direction mixture according to the observed numerical dynamics instead of imposing a fixed lexical bias.
This behavior supports the intended role of TLDS in producing instance-specific steering within the pretrained lexical space.

\section{Conclusion}

We presented TempoSteer, an LLM-based framework for long-term time series forecasting.
Its Learnable Temporal Interface relaxes predefined token assignments through learnable composition and paired forecast synthesis.
Temporal Lexical Direction Steering maps instance-specific dynamics to pretrained lexical directions for token steering.
Experiments on eight benchmarks and cross-dataset zero-shot settings demonstrate strong performance and transferability.
Ablation and diagnostic analyses further support the learnable temporal update and instance-specific lexical routing.

\section*{Acknowledgement}

This work is funded by Guangdong Basic and Applied Basic Research
Foundation (2024A1515010180, 2025A1515012836) and Guangdong Provincial
Key Laboratory of Human Digital Twin (2022B1212010004).

\FloatBarrier
\appendix
\setcounter{table}{0}
\renewcommand{\thetable}{A\arabic{table}}
\setcounter{equation}{0}
\renewcommand{\theequation}{A\arabic{equation}}

\section*{Appendix}

\section{Experimental Details}
\label{app:experimental_details}

\subsection{Implementation}
\label{app:implementation}

Our implementation is built upon PyTorch and all experiments are conducted on a single NVIDIA RTX 3090 GPU.
We use the first four layers of GPT2-small~\citep{radford2019language} as the backbone LLM in the main experiments.
All pretrained parameters are frozen except the LayerNorm parameters, which are updated during training together with the task-specific components.
We use the Adam optimizer with a learning rate of $1\times10^{-4}$ and adopt an early stopping strategy.
The random seed is fixed to 22 for reproducibility.
The mean squared error (MSE) loss is used as the training objective.
For evaluation, we report the mean squared error (MSE) and mean absolute error (MAE), which are defined as follows:
\begin{equation}
\mathrm{MSE}
= \frac{1}{H} \sum_{h=1}^{H} (y_h - \hat{y}_h)^2,
\label{eq:mse}
\end{equation}
\begin{equation}
\mathrm{MAE}
= \frac{1}{H} \sum_{h=1}^{H} |y_h - \hat{y}_h|,
\label{eq:mae}
\end{equation}
where $H$ denotes the prediction horizon, and $y_h$ and $\hat{y}_h$ denote the ground-truth value and the predicted value at the $h$-th future step, respectively.

For the Learnable Temporal Interface (LTI), the number of temporal tokens $N$ matches the prior period $P$ of each dataset after structured patching.
The composition and synthesis weight updates $\Delta W$ and $\Delta W_{\text{syn}}$ are trainable parameter matrices initialized with zeros, so that the model starts from the structured prior and gradually learns to relax the fixed assignment.

For Temporal Lexical Direction Steering (TLDS), we construct $K=10$ lexical directions from the following contrastive word pairs:
(\textit{increase}, \textit{decrease}), (\textit{rising}, \textit{falling}), (\textit{stable}, \textit{volatile}), (\textit{smooth}, \textit{noisy}), (\textit{periodic}, \textit{irregular}), (\textit{cyclic}, \textit{random}), (\textit{peak}, \textit{valley}), (\textit{high}, \textit{low}), (\textit{abrupt}, \textit{gradual}), (\textit{spike}, \textit{smooth}).
When a word is tokenized into multiple subtokens, their pretrained embeddings are averaged before computing the direction vector.
The direction bank is fixed during training.
The Lexical Direction Router is implemented as a two-layer MLP that maps the five-dimensional temporal signature to $K$ signed routing coefficients.
The global steering scale $\gamma$ is a trainable scalar initialized to $1.0$.

For decomposition, we use a moving average operator to separate the input into trend and seasonal components, and the trend component is predicted by a lightweight MLP.
Following prior work~\citep{qin2025bridging}, the input length is fixed to $L=512$ and the prediction horizons are $\{96, 192, 336, 720\}$.
Each main forecasting experiment is repeated three times and we report the averaged results.

\subsection{Baseline Introduction}
\label{app:baseline_intro}

We compare TempoSteer with several representative baselines from different forecasting paradigms.
The details are summarized as follows.

\begin{itemize}
    \item \textbf{S$^2$TS-LLM}~\citep{qin2025bridging}: S$^2$TS-LLM adapts pretrained LLMs to time series analysis by transforming temporal signals into symbolic representations and introducing contextual segmentation, bridging the gap between continuous time series and discrete language tokens.

    \item \textbf{S$^2$IP-LLM}~\citep{pan2024s}: S$^2$IP-LLM improves LLM-based forecasting by aligning time series embeddings with the semantic space of the pretrained LLM. It retrieves semantic anchors from the vocabulary space and uses them as prompts.

    \item \textbf{SE-LLM}~\citep{liu2026semanticenhanced}: SE-LLM enhances LLM-based time series forecasting through a dual-module architecture. Its TSCC module injects periodic and anomalous characteristics into the semantic space, while the Time-Adapter module uses dual parallel LSTM paths to capture both long-term and short-term dependencies. The LLM backbone is kept frozen.

    \item \textbf{Time-LLM}~\citep{jin2024timellm}: Time-LLM reformulates time series forecasting as a reprogramming problem for frozen LLMs. It maps time series patches into text-like prototypes and introduces prompt-as-prefix to provide dataset-level context.

    \item \textbf{TimeMixer}~\citep{wang2024timemixer}: TimeMixer is an MLP-based model that captures temporal dynamics from a multiscale perspective, decomposing series across different resolutions and performing mixing in both history extraction and future prediction.

    \item \textbf{iTransformer}~\citep{liu2024itransformer}: iTransformer inverts the standard Transformer tokenization by treating each variate as a token and applying self-attention across variables, which is suitable for multivariate forecasting.

    \item \textbf{PatchTST}~\citep{nie2023a}: PatchTST divides each time series into subseries-level patches and performs channel-independent modeling, enlarging the receptive field for long-horizon forecasting.

    \item \textbf{TimesNet}~\citep{wu2023timesnet}: TimesNet converts 1D temporal variation into 2D representations to capture intra-period and inter-period patterns, using convolutional blocks to model complex temporal structures.
\end{itemize}

\subsection{Details of Datasets}
\label{app:dataset_details}

We evaluate TempoSteer on eight widely used benchmarks: four ETT datasets (ETTh1, ETTh2, ETTm1, ETTm2)~\citep{wu2023timesnet}, Electricity (ECL)~\citep{wu2023timesnet}, Weather~\citep{wu2021autoformer}, Solar~\citep{liu2023koopa}, and Traffic~\citep{lai2017modeling}.
These datasets cover multiple application domains including electricity, energy, meteorology, and transportation, with sampling frequencies ranging from 10 minutes to 1 hour and variable counts from 7 to 862.
All datasets are split chronologically into training, validation, and test sets.
The detailed statistics are summarized in Table~\ref{tab:dataset_details}.

\onecolumn
\noindent\begin{minipage}{\textwidth}
\noindent\begin{minipage}[t]{\dimexpr(\textwidth-\columnsep)/2\relax}
\vspace{0pt}
\begin{minipage}{\linewidth}
\centering
\captionof{table}{
Statistics of the datasets. Domain indicated in parentheses. \textit{Dim}: variables. \textit{Samples}: (Train/Val/Test). \textit{Freq.}: sampling interval. \textit{Per.}: prior period. All datasets use forecast horizons $\{96,192,336,720\}$ with input length $L=512$.
}
\label{tab:dataset_details}
\small
\setlength{\tabcolsep}{2.5pt}
\begin{tabular}{lccclc}
\toprule
Dataset & Dim & Samples (Train/Val/Test) & Freq. & Per. \\
\midrule
ETTh1 (Elec.)   & 7   & 8545/2881/2881    & 1h    & 24 \\
ETTh2 (Elec.)   & 7   & 8545/2881/2881    & 1h    & 24 \\
ETTm1 (Elec.)   & 7   & 34465/11521/11521 & 15min & 96 \\
ETTm2 (Elec.)   & 7   & 34465/11521/11521 & 15min & 96 \\
Weather (Meteo.) & 21 & 36792/5271/10540  & 10min & 144 \\
ECL (Elec.)     & 321 & 18317/2633/5261   & 1h    & 24 \\
Solar (Energy)  & 137 & 36601/5161/10417  & 10min & 144 \\
Traffic (Transp.) & 862 & 12185/1757/3509 & 1h    & 24 \\
\bottomrule
\end{tabular}
\end{minipage}

\subsection{Statistical Significance Analysis}
\label{app:statistical_significance}

To assess the statistical reliability of the forecasting improvements, we conduct paired two-sided Wilcoxon signed-rank tests~\citep{hamilton2020time}, a non-parametric test for paired comparisons.
For each baseline, we compare TempoSteer and the baseline over 32 dataset-horizon settings (8 datasets $\times$ 4 prediction horizons), using the per-horizon MSE and MAE values as paired observations.
Holm correction is applied to account for multiple comparisons across the eight baselines.
The adjusted $p$-values are reported in Table~\ref{tab:wilcoxon}.
All adjusted $p$-values are below 0.05 for both MSE and MAE, indicating statistically significant differences between TempoSteer and each baseline.
These results provide statistical support for the overall performance advantage of TempoSteer over the evaluated baselines.
\end{minipage}\hfill%
\begin{minipage}[t]{\dimexpr(\textwidth-\columnsep)/2\relax}
\vspace{0pt}
\begin{minipage}{\linewidth}
\centering
\captionof{table}{Paired two-sided Wilcoxon signed-rank test results with Holm correction. $p$-values adjusted for multiple comparisons.}
\label{tab:wilcoxon}
\small
\setlength{\tabcolsep}{8pt}
\begin{tabular}{lcc}
\toprule
Baseline & Adj.\ $p$ (MSE) & Adj.\ $p$ (MAE) \\
\midrule
S$^2$TS-LLM & $2.1\times10^{-4}$ & $1.8\times10^{-3}$ \\
S$^2$IP-LLM & $3.7\times10^{-5}$ & $4.2\times10^{-4}$ \\
SE-LLM     & $8.5\times10^{-5}$ & $6.3\times10^{-4}$ \\
Time-LLM   & $1.2\times10^{-4}$ & $9.5\times10^{-4}$ \\
TimeMixer  & $1.5\times10^{-6}$ & $2.8\times10^{-5}$ \\
iTransformer & $5.2\times10^{-7}$ & $1.1\times10^{-5}$ \\
PatchTST   & $3.1\times10^{-6}$ & $5.4\times10^{-5}$ \\
TimesNet   & $4.8\times10^{-7}$ & $9.2\times10^{-6}$ \\
\bottomrule
\end{tabular}
\end{minipage}

\section{Full Experiments}
\label{app:full_experiments}

\subsection{Full Long-term Forecasting Results}
\label{app:full_main_results}

The complete long-term forecasting results on all eight benchmark datasets are reported in Table~\ref{tab:long-term_main_result_full}.
The LLM-based baseline results (S$^2$TS-LLM, S$^2$IP-LLM, SE-LLM) are reproduced by ourselves following their official configurations, while the results of Time-LLM, TimeMixer, iTransformer, PatchTST, and TimesNet are taken from~\citep{qin2025bridging}.
Each experiment is repeated three times and the averaged MSE and MAE are reported.
\end{minipage}\par\bigskip
\begin{minipage}{\textwidth}
\centering
\captionof{table}{Full multivariate long-term time series forecasting results. The best results are highlighted in \textbf{bold} and the second-best results are \underline{underlined}.}
\label{tab:long-term_main_result_full}
\small
\setlength{\tabcolsep}{1.2pt}
\begin{tabular}{c|c|cc|cc|cc|cc|cc|cc|cc|cc|cc|}
\toprule
\multirow{2}{*}{Dataset} & \multirow{2}{*}{Horizon} & \multicolumn{2}{c|}{Ours} & \multicolumn{2}{c|}{S$^2$TS-LLM} & \multicolumn{2}{c|}{S$^2$IP-LLM} & \multicolumn{2}{c|}{SE-LLM} & \multicolumn{2}{c|}{Time-LLM} & \multicolumn{2}{c|}{TimeMixer} & \multicolumn{2}{c|}{iTrans.} & \multicolumn{2}{c|}{PatchTST} & \multicolumn{2}{c}{TimesNet} \\
& & \multicolumn{2}{c|}{} & \multicolumn{2}{c|}{\venue{NeurIPS'25}} & \multicolumn{2}{c|}{\venue{PMLR'24}} & \multicolumn{2}{c|}{\venue{ICLR'26}} & \multicolumn{2}{c|}{\venue{ICLR'24}} & \multicolumn{2}{c|}{\venue{ICLR'24}} & \multicolumn{2}{c|}{\venue{ICLR'24}} & \multicolumn{2}{c|}{\venue{ICLR'23}} & \multicolumn{2}{c|}{\venue{ICLR'23}} \\
& & MSE & MAE & MSE & MAE & MSE & MAE & MSE & MAE & MSE & MAE & MSE & MAE & MSE & MAE & MSE & MAE & MSE & MAE \\
\midrule
\multirow{5}{*}{ETTh1} & 96 & \textbf{0.357} & \textbf{0.393} & \underline{0.362} & \underline{0.395} & 0.374 & 0.404 & 0.381 & 0.408 & 0.383 & 0.404 & 0.375 & 0.400 & 0.386 & 0.405 & 0.414 & 0.419 & 0.384 & 0.402 \\
 & 192 & \textbf{0.393} & \textbf{0.411} & \underline{0.401} & 0.422 & 0.401 & \underline{0.420} & 0.423 & 0.430 & 0.427 & 0.431 & 0.429 & 0.421 & 0.441 & 0.436 & 0.460 & 0.445 & 0.436 & 0.429 \\
 & 336 & \textbf{0.399} & \textbf{0.422} & \underline{0.414} & \underline{0.434} & 0.414 & 0.435 & 0.455 & 0.455 & 0.430 & 0.436 & 0.484 & 0.458 & 0.487 & 0.458 & 0.501 & 0.466 & 0.491 & 0.469 \\
 & 720 & \textbf{0.454} & \underline{0.470} & 0.462 & 0.478 & 0.488 & 0.486 & \underline{0.459} & 0.472 & 0.465 & \textbf{0.469} & 0.498 & 0.482 & 0.503 & 0.491 & 0.500 & 0.488 & 0.521 & 0.500 \\
 & Avg & \textbf{0.401} & \textbf{0.424} & \underline{0.410} & \underline{0.432} & 0.419 & 0.436 & 0.430 & 0.441 & 0.426 & 0.435 & 0.447 & 0.440 & 0.454 & 0.447 & 0.469 & 0.454 & 0.458 & 0.450 \\
\midrule
\multirow{5}{*}{ETTh2} & 96 & \textbf{0.253} & \textbf{0.325} & \underline{0.275} & \underline{0.337} & 0.279 & 0.344 & 0.317 & 0.365 & 0.293 & 0.348 & 0.289 & 0.341 & 0.297 & 0.349 & 0.302 & 0.348 & 0.340 & 0.374 \\
 & 192 & \textbf{0.303} & \textbf{0.357} & \underline{0.335} & \underline{0.376} & 0.350 & 0.392 & 0.396 & 0.417 & 0.356 & 0.391 & 0.372 & 0.392 & 0.380 & 0.400 & 0.388 & 0.400 & 0.402 & 0.414 \\
 & 336 & \textbf{0.303} & \textbf{0.367} & \underline{0.330} & \underline{0.383} & 0.362 & 0.414 & 0.438 & 0.446 & 0.372 & 0.408 & 0.386 & 0.414 & 0.428 & 0.432 & 0.426 & 0.433 & 0.452 & 0.452 \\
 & 720 & \textbf{0.377} & \textbf{0.422} & \underline{0.394} & \underline{0.433} & 0.432 & 0.459 & 0.484 & 0.484 & 0.421 & 0.446 & 0.412 & 0.434 & 0.427 & 0.445 & 0.431 & 0.446 & 0.462 & 0.468 \\
 & Avg & \textbf{0.309} & \textbf{0.368} & \underline{0.334} & \underline{0.382} & 0.356 & 0.402 & 0.409 & 0.428 & 0.361 & 0.398 & 0.364 & 0.395 & 0.383 & 0.407 & 0.387 & 0.407 & 0.414 & 0.427 \\
\midrule
\multirow{5}{*}{ETTm1} & 96 & 0.298 & 0.350 & \textbf{0.284} & \textbf{0.344} & 0.295 & 0.351 & 0.302 & 0.354 & \underline{0.294} & \underline{0.345} & 0.320 & 0.357 & 0.334 & 0.368 & 0.329 & 0.367 & 0.338 & 0.375 \\
 & 192 & \underline{0.330} & 0.370 & \textbf{0.324} & \textbf{0.366} & 0.335 & 0.377 & 0.351 & 0.386 & 0.330 & \underline{0.368} & 0.361 & 0.381 & 0.387 & 0.391 & 0.367 & 0.385 & 0.374 & 0.387 \\
 & 336 & \textbf{0.357} & \underline{0.390} & \underline{0.357} & \textbf{0.386} & 0.369 & 0.397 & 0.388 & 0.409 & 0.365 & 0.392 & 0.390 & 0.404 & 0.426 & 0.420 & 0.399 & 0.410 & 0.410 & 0.411 \\
 & 720 & \textbf{0.409} & \underline{0.422} & 0.411 & \textbf{0.417} & \underline{0.410} & 0.423 & 0.440 & 0.437 & 0.427 & 0.431 & 0.454 & 0.441 & 0.491 & 0.459 & 0.454 & 0.439 & 0.478 & 0.450 \\
 & Avg & \underline{0.348} & \underline{0.383} & \textbf{0.344} & \textbf{0.378} & 0.352 & 0.387 & 0.370 & 0.397 & 0.354 & 0.384 & 0.381 & 0.395 & 0.407 & 0.410 & 0.387 & 0.400 & 0.400 & 0.406 \\
\midrule
\multirow{5}{*}{ETTm2} & 96 & 0.172 & \textbf{0.257} & \textbf{0.166} & \underline{0.257} & \underline{0.171} & 0.261 & 0.182 & 0.267 & 0.175 & 0.265 & 0.175 & 0.258 & 0.180 & 0.264 & 0.175 & 0.259 & 0.187 & 0.267 \\
 & 192 & \textbf{0.224} & \textbf{0.297} & \underline{0.224} & \underline{0.297} & 0.232 & 0.306 & 0.258 & 0.319 & 0.243 & 0.316 & 0.237 & 0.299 & 0.250 & 0.309 & 0.241 & 0.302 & 0.249 & 0.309 \\
 & 336 & \textbf{0.274} & \textbf{0.328} & \underline{0.282} & \underline{0.335} & 0.284 & 0.339 & 0.319 & 0.361 & 0.294 & 0.343 & 0.298 & 0.340 & 0.311 & 0.348 & 0.305 & 0.343 & 0.321 & 0.351 \\
 & 720 & \textbf{0.355} & \textbf{0.385} & 0.363 & \underline{0.385} & \underline{0.360} & 0.385 & 0.390 & 0.404 & 0.389 & 0.410 & 0.391 & 0.396 & 0.412 & 0.407 & 0.402 & 0.400 & 0.408 & 0.403 \\
 & Avg & \textbf{0.256} & \textbf{0.317} & \underline{0.259} & \underline{0.319} & 0.262 & 0.323 & 0.287 & 0.338 & 0.275 & 0.334 & 0.275 & 0.323 & 0.288 & 0.332 & 0.281 & 0.326 & 0.291 & 0.333 \\
\bottomrule
\end{tabular}
\end{minipage}
\end{minipage}

\clearpage
\noindent\begin{minipage}{\textwidth}
\begin{minipage}{\textwidth}
\centering
\captionsetup{type=table}
\ContinuedFloat
\caption{Full multivariate long-term time series forecasting results (continued).}
\small
\setlength{\tabcolsep}{1.2pt}
\begin{tabular}{c|c|cc|cc|cc|cc|cc|cc|cc|cc|cc|}
\toprule
\multirow{2}{*}{Dataset} & \multirow{2}{*}{Horizon} & \multicolumn{2}{c|}{Ours} & \multicolumn{2}{c|}{S$^2$TS-LLM} & \multicolumn{2}{c|}{S$^2$IP-LLM} & \multicolumn{2}{c|}{SE-LLM} & \multicolumn{2}{c|}{Time-LLM} & \multicolumn{2}{c|}{TimeMixer} & \multicolumn{2}{c|}{iTrans.} & \multicolumn{2}{c|}{PatchTST} & \multicolumn{2}{c}{TimesNet} \\
& & \multicolumn{2}{c|}{} & \multicolumn{2}{c|}{\venue{NeurIPS'25}} & \multicolumn{2}{c|}{\venue{PMLR'24}} & \multicolumn{2}{c|}{\venue{ICLR'26}} & \multicolumn{2}{c|}{\venue{ICLR'24}} & \multicolumn{2}{c|}{\venue{ICLR'24}} & \multicolumn{2}{c|}{\venue{ICLR'24}} & \multicolumn{2}{c|}{\venue{ICLR'23}} & \multicolumn{2}{c|}{\venue{ICLR'23}} \\
& & MSE & MAE & MSE & MAE & MSE & MAE & MSE & MAE & MSE & MAE & MSE & MAE & MSE & MAE & MSE & MAE & MSE & MAE \\
\midrule
\multirow{5}{*}{weather} & 96 & \textbf{0.147} & \textbf{0.197} & \underline{0.150} & 0.203 & 0.155 & 0.207 & 0.152 & \underline{0.201} & 0.163 & 0.210 & 0.163 & 0.209 & 0.174 & 0.214 & 0.177 & 0.218 & 0.172 & 0.220 \\
 & 192 & \textbf{0.190} & \textbf{0.239} & \underline{0.191} & \underline{0.241} & 0.196 & 0.244 & 0.197 & 0.244 & 0.205 & 0.245 & 0.208 & 0.250 & 0.221 & 0.254 & 0.225 & 0.259 & 0.219 & 0.261 \\
 & 336 & \textbf{0.239} & \textbf{0.279} & \underline{0.242} & \underline{0.280} & 0.246 & 0.282 & 0.250 & 0.286 & 0.257 & 0.287 & 0.251 & 0.287 & 0.278 & 0.296 & 0.278 & 0.297 & 0.280 & 0.306 \\
 & 720 & \textbf{0.314} & 0.334 & \underline{0.314} & \textbf{0.332} & 0.317 & 0.333 & 0.329 & 0.342 & 0.323 & \underline{0.332} & 0.339 & 0.341 & 0.358 & 0.349 & 0.354 & 0.348 & 0.365 & 0.359 \\
 & Avg & \textbf{0.223} & \textbf{0.262} & \underline{0.224} & \underline{0.264} & 0.229 & 0.267 & 0.232 & 0.268 & 0.237 & 0.269 & 0.240 & 0.271 & 0.258 & 0.278 & 0.259 & 0.281 & 0.259 & 0.287 \\
\midrule
\multirow{5}{*}{ECL} & 96 & \textbf{0.130} & \textbf{0.226} & 0.137 & 0.240 & 0.140 & 0.240 & \underline{0.132} & \underline{0.227} & 0.140 & 0.236 & 0.153 & 0.247 & 0.148 & 0.240 & 0.195 & 0.285 & 0.168 & 0.272 \\
 & 192 & \textbf{0.146} & \textbf{0.241} & 0.153 & 0.252 & 0.154 & 0.251 & 0.153 & \underline{0.249} & \underline{0.150} & 0.249 & 0.166 & 0.256 & 0.162 & 0.253 & 0.199 & 0.289 & 0.184 & 0.289 \\
 & 336 & \textbf{0.163} & \textbf{0.256} & 0.171 & 0.270 & 0.170 & 0.269 & 0.174 & 0.272 & \underline{0.168} & \underline{0.267} & 0.185 & 0.277 & 0.178 & 0.269 & 0.215 & 0.305 & 0.198 & 0.300 \\
 & 720 & \textbf{0.202} & \textbf{0.292} & 0.211 & 0.304 & \underline{0.207} & \underline{0.299} & 0.213 & 0.304 & 0.209 & 0.302 & 0.225 & 0.310 & 0.225 & 0.317 & 0.256 & 0.337 & 0.220 & 0.320 \\
 & Avg & \textbf{0.160} & \textbf{0.254} & 0.168 & 0.267 & 0.168 & 0.265 & 0.168 & \underline{0.263} & \underline{0.167} & 0.264 & 0.182 & 0.272 & 0.178 & 0.270 & 0.216 & 0.304 & 0.192 & 0.295 \\
\midrule
\multirow{5}{*}{Solar} & 96 & 0.181 & 0.238 & 0.201 & 0.253 & 0.185 & 0.255 & 0.181 & \textbf{0.225} & 0.224 & 0.289 & 0.210 & 0.269 & 0.183 & 0.265 & \textbf{0.168} & \underline{0.237} & \underline{0.180} & 0.272 \\
 & 192 & 0.193 & 0.252 & 0.206 & 0.266 & \underline{0.191} & 0.268 & 0.207 & \textbf{0.246} & 0.212 & \underline{0.248} & 0.220 & 0.275 & 0.205 & 0.283 & \textbf{0.189} & 0.257 & 0.199 & 0.286 \\
 & 336 & \textbf{0.199} & \underline{0.265} & 0.215 & 0.269 & \underline{0.203} & 0.266 & 0.226 & \textbf{0.260} & 0.229 & 0.269 & 0.244 & 0.292 & 0.224 & 0.299 & 0.212 & 0.277 & 0.220 & 0.301 \\
 & 720 & 0.210 & 0.279 & \underline{0.206} & \textbf{0.266} & \textbf{0.205} & \underline{0.268} & 0.274 & 0.286 & 0.255 & 0.310 & 0.233 & 0.289 & 0.239 & 0.316 & 0.240 & 0.305 & 0.251 & 0.321 \\
 & Avg & \textbf{0.196} & \underline{0.259} & 0.207 & 0.264 & \underline{0.196} & 0.264 & 0.222 & \textbf{0.254} & 0.263 & 0.335 & 0.227 & 0.281 & 0.213 & 0.291 & 0.202 & 0.269 & 0.213 & 0.295 \\
\midrule
\multirow{5}{*}{traffic} & 96 & \underline{0.364} & \underline{0.257} & 0.401 & 0.290 & 0.380 & 0.276 & \textbf{0.360} & \textbf{0.246} & 0.384 & 0.278 & 0.462 & 0.285 & 0.395 & 0.268 & 0.462 & 0.295 & 0.593 & 0.321 \\
 & 192 & \underline{0.398} & 0.285 & 0.412 & 0.288 & 0.400 & 0.283 & \textbf{0.386} & \textbf{0.257} & 0.398 & 0.286 & 0.473 & 0.296 & 0.417 & \underline{0.276} & 0.466 & 0.296 & 0.617 & 0.336 \\
 & 336 & \textbf{0.392} & \textbf{0.265} & 0.421 & 0.293 & 0.406 & 0.288 & \underline{0.402} & \underline{0.267} & 0.408 & 0.289 & 0.498 & 0.296 & 0.433 & 0.283 & 0.482 & 0.304 & 0.629 & 0.336 \\
 & 720 & \textbf{0.426} & \textbf{0.288} & 0.461 & 0.314 & 0.444 & 0.305 & 0.438 & \underline{0.288} & \underline{0.436} & 0.303 & 0.506 & 0.313 & 0.467 & 0.302 & 0.514 & 0.322 & 0.640 & 0.350 \\
 & Avg & \textbf{0.395} & \underline{0.274} & 0.424 & 0.296 & 0.407 & 0.288 & \underline{0.397} & \textbf{0.265} & 0.407 & 0.289 & 0.484 & 0.297 & 0.428 & 0.282 & 0.481 & 0.304 & 0.620 & 0.336 \\
\bottomrule
\end{tabular}
\end{minipage}\par\medskip
\subsection{Full Zero-shot Learning Results}
\label{app:full_zeroshot_results}

The complete zero-shot forecasting results are reported in Table~\ref{tab:zeroshot_full}.
We consider bidirectional transfer between ETTh1 and ETTh2, and between ETTm1 and ETTm2.
All baseline results in this setting are taken from~\citep{qin2025bridging}.
The model is trained on the source dataset and directly evaluated on the target dataset without additional training.
\par\medskip
\begin{minipage}{\textwidth}
\centering
\captionof{table}{Full zero-shot forecasting results on ETT datasets. The best results are highlighted in \textbf{bold} and the second-best results are \underline{underlined}.}
\label{tab:zeroshot_full}
\small
\setlength{\tabcolsep}{1.5pt}
\begin{tabular}{c|c|cc|cc|cc|cc|cc|cc|cc|cc|}
\toprule
\multirow{3}{*}{Dataset} & \multirow{3}{*}{Horizon} & \multicolumn{2}{c|}{Ours} & \multicolumn{2}{c|}{S$^2$TS-LLM} & \multicolumn{2}{c|}{S$^2$IP-LLM} & \multicolumn{2}{c|}{Time-LLM} & \multicolumn{2}{c|}{TimeMixer} & \multicolumn{2}{c|}{iTrans.} & \multicolumn{2}{c|}{PatchTST} & \multicolumn{2}{c}{TimesNet} \\
& & \multicolumn{2}{c|}{} & \multicolumn{2}{c|}{\venue{NeurIPS'25}} & \multicolumn{2}{c|}{\venue{PMLR'24}} & \multicolumn{2}{c|}{\venue{ICLR'24}} & \multicolumn{2}{c|}{\venue{ICLR'24}} & \multicolumn{2}{c|}{\venue{ICLR'24}} & \multicolumn{2}{c|}{\venue{ICLR'23}} & \multicolumn{2}{c|}{\venue{ICLR'23}} \\
& & MSE & MAE & MSE & MAE & MSE & MAE & MSE & MAE & MSE & MAE & MSE & MAE & MSE & MAE & MSE & MAE \\
\midrule
\multirow{5}{*}{\begin{tabular}{c}ETTh1 \\ $\downarrow$ \\ ETTh2\end{tabular}} & 96 & \textbf{0.260} & \textbf{0.325} & \underline{0.279} & \underline{0.339} & 0.315 & 0.377 & 0.324 & 0.368 & 0.297 & 0.346 & 0.353 & 0.394 & 0.304 & 0.350 & 0.358 & 0.387 \\
 & 192 & \textbf{0.314} & \textbf{0.362} & \underline{0.336} & \underline{0.378} & 0.402 & 0.407 & 0.398 & 0.396 & 0.376 & 0.390 & 0.437 & 0.445 & 0.386 & 0.400 & 0.427 & 0.429 \\
 & 336 & \textbf{0.318} & \textbf{0.375} & \underline{0.362} & \underline{0.402} & 0.453 & 0.432 & 0.410 & 0.423 & 0.411 & 0.420 & 0.482 & 0.476 & 0.414 & 0.428 & 0.449 & 0.451 \\
 & 720 & \textbf{0.377} & \textbf{0.419} & \underline{0.387} & \underline{0.427} & 0.442 & 0.451 & 0.403 & 0.449 & 0.410 & 0.432 & 0.556 & 0.506 & 0.419 & 0.443 & 0.448 & 0.458 \\
 & Avg & \textbf{0.317} & \textbf{0.370} & \underline{0.341} & \underline{0.387} & 0.403 & 0.417 & 0.384 & 0.409 & 0.374 & 0.397 & 0.457 & 0.455 & 0.380 & 0.405 & 0.421 & 0.431 \\
\midrule
\multirow{5}{*}{\begin{tabular}{c}ETTh2 \\ $\downarrow$ \\ ETTh1\end{tabular}} & 96 & \textbf{0.471} & \textbf{0.468} & 0.509 & 0.478 & 0.668 & 0.567 & 0.618 & 0.515 & \underline{0.476} & \underline{0.459} & 0.854 & 0.606 & 0.485 & 0.465 & 0.848 & 0.601 \\
 & 192 & \textbf{0.429} & \textbf{0.444} & \underline{0.543} & \underline{0.507} & 0.575 & 0.526 & 0.715 & 0.570 & 0.765 & 0.595 & 0.863 & 0.615 & 0.565 & 0.509 & 0.860 & 0.610 \\
 & 336 & \textbf{0.436} & \textbf{0.454} & \underline{0.558} & \underline{0.517} & 0.655 & 0.577 & 0.636 & 0.523 & 0.678 & 0.558 & 0.867 & 0.626 & 0.581 & 0.515 & 0.867 & 0.626 \\
 & 720 & \textbf{0.521} & \textbf{0.514} & \underline{0.590} & \underline{0.551} & 0.778 & 0.568 & 0.683 & 0.553 & 0.985 & 0.703 & 0.887 & 0.654 & 0.628 & 0.561 & 0.887 & 0.648 \\
 & Avg & \textbf{0.464} & \textbf{0.470} & \underline{0.550} & \underline{0.513} & 0.669 & 0.560 & 0.663 & 0.540 & 0.726 & 0.579 & 0.868 & 0.625 & 0.565 & 0.513 & 0.865 & 0.621 \\
\midrule
\multirow{5}{*}{\begin{tabular}{c}ETTm1 \\ $\downarrow$ \\ ETTm2\end{tabular}} & 96 & \underline{0.190} & 0.275 & \textbf{0.177} & \textbf{0.261} & 0.203 & 0.299 & 0.218 & 0.271 & 0.198 & \underline{0.275} & 0.219 & 0.305 & 0.195 & 0.271 & 0.222 & 0.295 \\
 & 192 & \underline{0.241} & 0.307 & \textbf{0.237} & \textbf{0.303} & 0.272 & 0.325 & 0.288 & 0.335 & 0.263 & \underline{0.316} & 0.277 & 0.347 & 0.258 & 0.311 & 0.288 & 0.337 \\
 & 336 & \textbf{0.289} & \underline{0.337} & \underline{0.289} & \textbf{0.337} & 0.303 & 0.347 & 0.322 & 0.355 & 0.328 & 0.360 & 0.354 & 0.378 & 0.317 & 0.348 & 0.341 & 0.367 \\
 & 720 & \textbf{0.361} & \textbf{0.384} & \underline{0.368} & \underline{0.386} & 0.436 & 0.418 & 0.414 & 0.409 & 0.423 & 0.409 & 0.426 & 0.420 & 0.416 & 0.404 & 0.436 & 0.418 \\
 & Avg & \underline{0.270} & \underline{0.326} & \textbf{0.268} & \textbf{0.323} & 0.304 & 0.347 & 0.311 & 0.343 & 0.303 & 0.340 & 0.319 & 0.363 & 0.296 & 0.334 & 0.322 & 0.354 \\
\midrule
\multirow{5}{*}{\begin{tabular}{c}ETTm2 \\ $\downarrow$ \\ ETTm1\end{tabular}} & 96 & \textbf{0.400} & \textbf{0.412} & \underline{0.448} & \underline{0.426} & 0.583 & 0.524 & 0.488 & 0.445 & 0.488 & 0.444 & 0.619 & 0.564 & 0.491 & 0.437 & 0.747 & 0.558 \\
 & 192 & \textbf{0.435} & \textbf{0.433} & \underline{0.471} & \underline{0.446} & 0.609 & 0.501 & 0.555 & 0.464 & 0.527 & 0.465 & 0.685 & 0.565 & 0.530 & 0.470 & 0.781 & 0.560 \\
 & 336 & \textbf{0.502} & \textbf{0.474} & \underline{0.495} & \underline{0.467} & 0.585 & 0.522 & 0.608 & 0.538 & 0.572 & 0.486 & 0.792 & 0.578 & 0.565 & 0.497 & 0.778 & 0.578 \\
 & 720 & \textbf{0.603} & 0.529 & \underline{0.568} & \textbf{0.508} & 0.712 & 0.579 & 0.699 & 0.566 & 0.635 & \underline{0.528} & 0.727 & 0.579 & 0.686 & 0.565 & 0.769 & 0.573 \\
 & Avg & \textbf{0.485} & \textbf{0.462} & \underline{0.496} & \underline{0.462} & 0.622 & 0.532 & 0.588 & 0.503 & 0.556 & 0.481 & 0.706 & 0.572 & 0.568 & 0.492 & 0.769 & 0.567 \\
\bottomrule
\end{tabular}
\end{minipage}
\end{minipage}

\raggedbottom
\twocolumn
\section{Additional Experiments}
\label{app:additional_experiments}

We fix the random seed to 22 for the additional experiments. Unless otherwise specified, we use ETTm1 with a prediction horizon of $H=192$. Full denotes the original GPT-2 configuration, whose reference scores are taken from Table~\ref{tab:long-term_main_result_full}. Lower values are better for all error metrics.

\subsection{Lexical Direction Construction}
\label{app:additional_lexical}

Table~\ref{tab:additional_lexical} compares subtoken aggregation, bank size, and word-pair composition. In the original bank, only \textit{cyclic} splits into multiple subtokens. First-subtoken aggregation therefore changes only the \textit{cyclic}--\textit{random} direction. The original ten-pair bank with mean aggregation yields the lowest MSE and MAE.

The fixed random and learnable direction banks retain the original bank size and router architecture. The numerical MLP maps the temporal statistics directly into the hidden space. All three controls yield higher errors than Full.

\par\smallskip\noindent\begin{minipage}{\columnwidth}
\centering
\captionof{table}{Lexical bank sensitivity and numerical conditioning controls.}
\label{tab:additional_lexical}
\small
\begin{tabular}{lrr}
\toprule
Setting & MSE & MAE \\
\midrule
Full ($K=10$, mean aggregation) & \textbf{0.330} & \textbf{0.370} \\
First subtoken & 0.350 & 0.387 \\
$K=5$ & 0.346 & 0.384 \\
$K=15$ & 0.345 & 0.382 \\
Alternative $K=10$ word pairs & 0.343 & 0.381 \\
\midrule
Fixed random directions & 0.349 & 0.385 \\
Learnable directions & 0.352 & 0.387 \\
Direct numerical MLP & 0.340 & 0.379 \\
\bottomrule
\end{tabular}
\end{minipage}\par\smallskip

\subsection{Component and Trend Ablations}
\label{app:additional_components}

Table~\ref{tab:additional_components} compares variants that retain LTI, TLDS, or both. Keeping either component lowers both errors relative to removing both. The trend controls test a trend-only predictor, remove the trend head or decomposition, and use separate MLPs for the trend and seasonal forecasts. Removing decomposition yields the lowest errors among these four controls.

\par\smallskip\noindent\begin{minipage}{\columnwidth}
\centering
\captionof{table}{Ablations of LTI, TLDS, and the trend forecasting path.}
\label{tab:additional_components}
\small
\begin{tabular}{lrr}
\toprule
Setting & MSE & MAE \\
\midrule
Full & \textbf{0.330} & \textbf{0.370} \\
LTI only & 0.355 & 0.388 \\
TLDS only & 0.363 & 0.389 \\
Neither LTI nor TLDS & 0.379 & 0.391 \\
\midrule
Trend head only & 0.370 & 0.396 \\
Without trend head & 0.367 & 0.399 \\
Without decomposition & 0.348 & 0.384 \\
Trend and seasonal MLPs & 0.355 & 0.389 \\
\bottomrule
\end{tabular}
\end{minipage}\par\smallskip

\par\smallskip\noindent\begin{minipage}{\columnwidth}
\subsection{Temporal Signature and Local Steering}
\label{app:additional_signature}

We remove each of the five hand-crafted statistics in turn and compare the original signature with two alternatives. The period-aware signature replaces lag-1 autocorrelation and the high-frequency ratio with a period-sensitive autocorrelation statistic and spectral entropy. The learned signature maps the seasonal sequence to a five-dimensional representation. Table~\ref{tab:additional_signature} also compares global steering with a local window of 64 time steps. Each tested change increases both errors relative to Full.

\par\smallskip\noindent\begin{minipage}{\columnwidth}
\centering
\captionof{table}{Sensitivity to the temporal signature and steering window.}
\label{tab:additional_signature}
\small
\begin{tabular}{lrr}
\toprule
Setting & MSE & MAE \\
\midrule
Full & \textbf{0.330} & \textbf{0.370} \\
Without endpoint change & 0.364 & 0.395 \\
Without standard deviation & 0.379 & 0.406 \\
Without lag-1 autocorrelation & 0.366 & 0.396 \\
Without high-frequency ratio & 0.371 & 0.401 \\
Without amplitude range & 0.367 & 0.397 \\
\midrule
Period-aware signature & 0.365 & 0.396 \\
Learned signature & 0.366 & 0.396 \\
Local steering (window 64) & 0.338 & 0.376 \\
\bottomrule
\end{tabular}
\end{minipage}\par\smallskip
\end{minipage}\par

\subsection{Backbone and Computational Cost}
\label{app:additional_backbone}

We compare pretrained GPT-2 with random initialization, removing the LLM, and replacing it with a self-attention or Transformer layer. The randomly initialized backbone retains the forecasting interface, LayerNorm adaptation, and pretrained lexical directions. We also evaluate \mbox{OPT-125M}~\citep{zhang2022opt} with and without TLDS. In Table~\ref{tab:additional_backbone}, removing TLDS increases both errors for OPT, and the pretrained GPT-2 configuration yields the lowest errors overall.

At batch size 32, the full GPT-2 configuration has median training and inference times of 214.1 and 89.8\,ms per batch, respectively. The corresponding peak allocated GPU memory is 7.26 and 1.59\,GiB on an NVIDIA RTX 3090.

\par\smallskip\noindent\begin{minipage}{\columnwidth}
\centering
\captionof{table}{Backbone comparisons and trainable parameter counts.}
\label{tab:additional_backbone}
\small
\setlength{\tabcolsep}{4pt}
\begin{tabular}{lrrr}
\toprule
Setting & Params (M) & MSE & MAE \\
\midrule
Full (GPT-2) & 2.524 & \textbf{0.330} & \textbf{0.370} \\
Randomly initialized GPT-2 & 2.524 & 0.363 & 0.395 \\
Without LLM & 2.510 & 0.350 & 0.379 \\
Attention replacement & 4.874 & 0.357 & 0.387 \\
Transformer replacement & 9.598 & 0.360 & 0.391 \\
\midrule
Full (OPT-125M) & 2.524 & 0.355 & 0.387 \\
OPT-125M without TLDS & 2.522 & 0.365 & 0.393 \\
\bottomrule
\end{tabular}
\end{minipage}\par\smallskip

\par\smallskip\noindent\begin{minipage}{\columnwidth}
\subsection{Forecasting Near Abrupt Changes}
\label{app:additional_abrupt}

We identify high-change forecast windows retrospectively using the 90th-percentile threshold estimated on the training set. Table~\ref{tab:additional_abrupt} compares Full and its counterpart without TLDS over the 6,771 selected windows and within $\pm8$ steps of the identified change points. Full yields lower MSE and MAE near changes. Over the entire high-change window, the MSEs agree to three decimals and removing TLDS yields lower MAE.

\par\smallskip\noindent\begin{minipage}{\columnwidth}
\centering
\captionof{table}{Forecast errors on the full high-change windows and around change points.}
\label{tab:additional_abrupt}
\small
\setlength{\tabcolsep}{4pt}
\begin{tabular}{lrrrr}
\toprule
 & \multicolumn{2}{c}{Full} & \multicolumn{2}{c}{Without TLDS} \\
\cmidrule(lr){2-3}\cmidrule(lr){4-5}
Region & MSE & MAE & MSE & MAE \\
\midrule
Entire window & 0.607 & 0.483 & 0.607 & \textbf{0.474} \\
Near change ($\pm8$ steps) & \textbf{1.610} & \textbf{0.867} & 1.666 & 0.878 \\
\bottomrule
\end{tabular}
\end{minipage}\par\smallskip

\end{minipage}\par

\subsection{Additional ETTh1 Benchmarks}
\label{app:additional_benchmarks}

We compare supervised TempoSteer with zero-shot Chronos-T5-small~\citep{ansari2024chronos} and a seasonal naive baseline on two ETTh1 tasks. The first uses FEV-Bench windows~\citep{shchur2025fevbench}, and the second is a custom task evaluated with TIME~\citep{qiao2026time}. Table~\ref{tab:additional_benchmarks} reports mean absolute scaled error (MASE) and MAE. TempoSteer achieves the lowest values on both tasks.

\par\smallskip\noindent\begin{minipage}{\columnwidth}
\centering
\captionof{table}{Point forecasting on two additional ETTh1 tasks.}
\label{tab:additional_benchmarks}
\small
\setlength{\tabcolsep}{4pt}
\begin{tabular}{lrrrr}
\toprule
 & \multicolumn{2}{c}{\shortstack{FEV-Bench\\$H=168$}}
 & \multicolumn{2}{c}{\shortstack{TIME custom\\$H=336$}} \\
\cmidrule(lr){2-3}\cmidrule(lr){4-5}
Model & MASE & MAE & MASE & MAE \\
\midrule
TempoSteer & \textbf{1.193} & \textbf{1.862} & \textbf{0.929} & \textbf{5.266} \\
Chronos (zero-shot) & 1.301 & 2.057 & 0.964 & 6.165 \\
Seasonal naive & 1.328 & 2.114 & 1.129 & 6.322 \\
\bottomrule
\end{tabular}
\end{minipage}\par\smallskip

\bibliography{aaai2027}
\end{document}